%% file: main.tex
\documentclass{article}

\usepackage{iclr2027_conference,times}
\usepackage[T1]{fontenc}
\usepackage[utf8]{inputenc}
\usepackage[protrusion=true,expansion=false]{microtype}
\usepackage{amsmath,amssymb,mathtools}
\usepackage{booktabs}
\usepackage{graphicx}
\usepackage{float}
\usepackage{subcaption}
\usepackage{xcolor}
\usepackage{hyperref}
\hypersetup{hidelinks}
\usepackage{url}
\usepackage[nameinlink,capitalise,noabbrev]{cleveref}

\graphicspath{{figures/}}

\title{Numeral Base Determines the Fourier\\ Features of Language Models}
\author{%
    \begin{tabular}{@{}ccc@{}}
      \parbox[t]{0.29\textwidth}{\centering
        \textbf{Alper Y\i ld\i r\i m}\\
        \normalfont\small Pr(Ai)\textsuperscript{2}R Group\\[-2pt]
        \strut\\[-2pt]
        {\fontsize{6.5}{8}\selectfont\texttt{yildirim.alper.dev@gmail.com}}}
      &
      \parbox[t]{0.29\textwidth}{\centering
        \textbf{Patrick Lutz}\\
        \normalfont\small Boston University\\
        \strut\\[-2pt]
        {\fontsize{6.5}{8}\selectfont\texttt{plutz@bu.edu}}}
      &
      \parbox[t]{0.29\textwidth}{\centering
        \textbf{Atticus Geiger}\\
        \normalfont\small Goodfire\\
        Pr(Ai)\textsuperscript{2}R Group\\[-2pt]
        {\fontsize{6.5}{8}\selectfont\texttt{atticus@goodfire.ai}}}
    \end{tabular}%
  }%

\iclrfinalcopy

\begin{document}
\maketitle
\fancyhead{}
\renewcommand{\headrulewidth}{0pt}

\begin{abstract}
If a language model were trained on text with numbers written in a different base, how would it represent them?
Typical language models are trained on base-10 numbers and learn representations that consist of Fourier features with periods matching this numeral base, i.e., 10, 5, 10/3, 10/4, and 2.
We investigate how the numeral base in data influences the learned representations of numbers by rewriting every number in a pretraining corpus to be expressed in an alternative base.
For each alternative language model, we (1) input an addition problem, (2) identify subspaces in the residual stream that contain the harmonics of the sum, and (3) patch in counterfactual representations from a different addition problem.
For example, to replace a sum in a base-7 language model we patch subspaces for Fourier representations of periods \(7\), \(7/2\), and \(7/3\).
Across the bases 6, 7, 8, 9, and 10, we find that patching the full harmonic family gives the strongest control over which sum the model outputs.
We identify a sparse set of MLP neurons (about 1\% per layer) by their contributions to the sum’s Fourier harmonics and patch their activations to control the predicted digit in all five models.
Finally, we leverage our analysis to understand how models implement a ``carry'' operation, and find that when the sum of the units digits reaches the base, the phase encoding the next digit shifts to reflect the carry.
Together, our results provide a demonstration of how pretraining data shapes the representations learned by language models.
\end{abstract}

\section{Introduction}
\label{sec:introduction}
\begin{figure}[t!]
    \centering
    \includegraphics[width=0.86\linewidth]{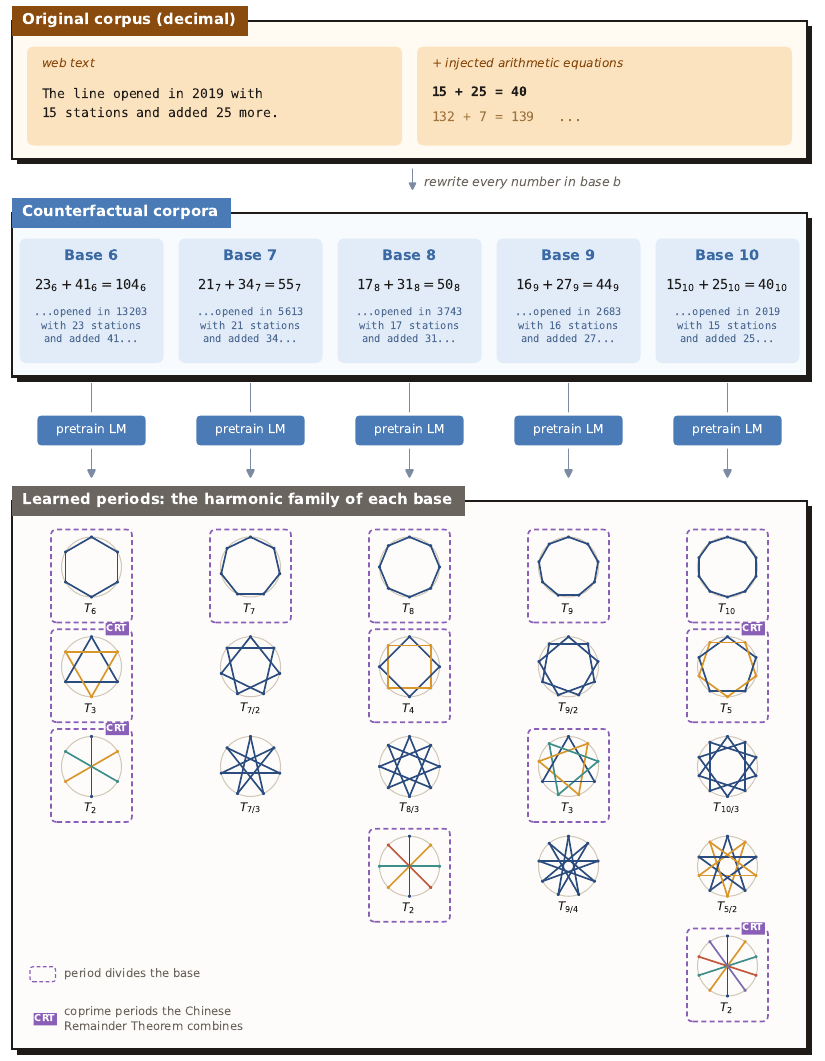}
\caption{Each model learns the harmonic family of its base: the periods \(b/k\) for \(k=1,\dots,\lfloor b/2\rfloor\).
Starting from a base-10 corpus of web text with interleaved arithmetic equations, we rewrite every number in each base \(b \in \{6,7,8,9\}\) and pretrain one language model per base, including base-10 (Appendix~\ref{app:reproducibility}).
For harmonic \(k\), each polygon connects digits \(k\) positions apart. The number of vertices in one polygon gives the number of distinct phases, and the number of polygons gives the number of digits that share each phase.
Dashed boxes mark periods that are integer divisors of the base. The CRT tags identify the coprime pairs whose residues together determine the units digit: \(2\) and \(3\) in base-6, and \(2\) and \(5\) in base-10.
The unboxed periods are the additional, non-integer periods predicted by the harmonic account.}
    \label{fig:overview}
\end{figure}

How does pretraining data shape the representations and computations a language model learns?
Structure in the world gives rise to statistical regularities in training data, which in turn shape the geometry of learned representations \citep{pennington-etal-2014-glove,kozlowski2019geometry,saxe2019mathematical,shai2024transformers,engels2025not,korchinski2025emergence,model2025,parkhierarchical,karkada2026symmetrylanguagestatisticsshapes,prieto2026correlations,bhalla2026sae,wurgaft2026manifoldsteeringrevealsshared,feucht2026arithmetic,bigelow2026stories,fel2026structuring,geiger2026world, michaud2026charactercount}.
In language models, the months of the year form a circle in calendar order \citep{engels2025not}, historical years trace a smooth curve \citep{model2025}, and the number of characters since the last line break traces a helix-like curve that the model uses to predict where to break the next line \citep{gurnee2025when}.
We extend this line of research by asking how a language model's representations and computations would change if the world that produced its training data were structured differently.

We study a specific instance of this question by changing the base in which numbers are written.
In base-10 notation the sum \(4+3\) is written \(7\), while in base-7 notation the same sum is written \(10\).
We have an increasingly comprehensive understanding of base-10 representations: toy models trained on modular addition learn algorithms that operate on Fourier features \citep{NandaGrok,zhong2023pizza}; pretrained language models use Fourier features to add base-10 numbers \citep{zhoufourier,kantamnenihelix,feucht2026arithmetic}; and Fourier peaks at periods \(2\), \(5\), and \(10\) recur in number embeddings across architectures and training conditions \citep{fu2026convergentevolutiondifferentlanguage}.

Concurrent work by \citet{fu2026convergentevolutiondifferentlanguage} investigates alternative numeral bases by training models on six-digit addition in base-10, base-15, and base-16.
They appeal to the Chinese Remainder Theorem to explain why the base-10 and base-15 models learn to represent residues modulo the base's coprime factors (\(2\) and \(5\) for base-10, \(3\) and \(5\) for base-15), while the base-16 model shows little structure because \(16\) admits no such factorization.
However, the base-10 and base-15 spectra show the full harmonic family, raising the question of what the harmonics with non-integer periods contribute to addition.
Additionally, while their experiments train language models only on addition tasks, ours use a pretraining corpus of text and arithmetic equations which places different demands on number representations.
In this setting, we find the full harmonic family in every base we test, including base-7, base-8, and base-9, all of which lack a coprime factorization.
Patching the full family gives the strongest control over the predicted digit.
Leaving out a harmonic weakens the intervention even when its period is non-integer, as with periods \(10/3\) and \(10/4\) in base-10.

For each base from 6 through 10, we rewrite every number in a pretraining corpus in that base and train a separate 126M-parameter language model.
We give each model addition problems and identify subspaces in the residual stream that encode the phase of the sum at each harmonic.
We then perform interchange interventions between pairs of problems whose sums differ at the digit being tested.
For each harmonic, we patch the phase from the counterfactual problem into the original activation without altering the magnitude.
We measure how often the model predicts the counterfactual digit and repeat the intervention at control periods outside the harmonic family.

Our central contributions are:
\begin{enumerate}
    \item \textbf{The numeral base determines which Fourier features the model learns.}
    In each base \(b\), the model learns the complete harmonic family for its units digit, i.e., periods \(b,\, b/2,\, \ldots,\, b/\lfloor b/2\rfloor\).
    This includes harmonics with non-integer periods and harmonics whose integer periods share a common factor.

    \item \textbf{The full harmonic family gives the full control over digit predictions without magnitude amplification.}
    \citet{feucht2026arithmetic} steer predictions toward a counterfactual answer by amplifying Fourier features to ten times their original magnitude.
    \citet{kantamnenihelix} patch a fitted helix without amplification and report an increase in the counterfactual answer's logit, leaving open how often the model predicts that answer.
    In our experiments, patching the full family at its original magnitude makes the counterfactual digit the model's top prediction in 88--99.5\% of cases across the five bases and two digit positions tested.
    Leaving out a harmonic weakens the intervention, including when its period is non-integer.

    \item \textbf{We can identify neurons that control digit predictions by the Fourier harmonics they write.}
    We rank neurons by how strongly their activations vary with each harmonic of the sum and how strongly their output vectors project onto that harmonic's subspace.
    Across all five models, patching the top \(1\%\) of neurons per layer recovers 96--100\% of the increase in the counterfactual digit's logit margin obtained by patching every MLP neuron.

    \item \textbf{The representation of the next digit shifts at the carry threshold in every base.}
    As the sum of the units digits increases, the phase encoding the next digit stays nearly constant until that sum reaches the base, then shifts toward the next digit.
    In Qwen3.5-9B-Base, this step emerges in later layers.
    In earlier layers, the tens phase advances gradually at one tenth the rate of the units phase.
\end{enumerate}

\section{Setup and Method}
\label{sec:methods}

\begin{figure}[t]
    \centering
    \includegraphics[width=\linewidth]{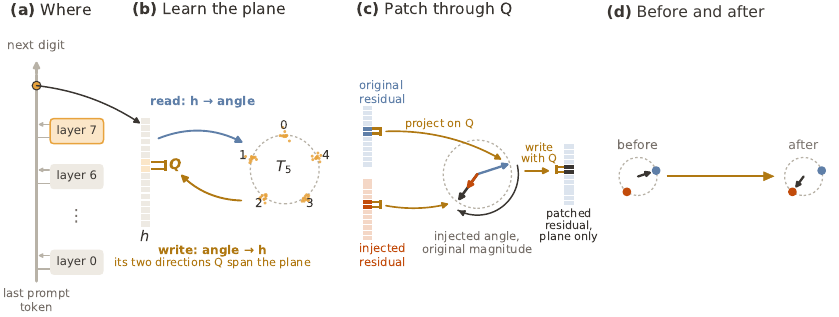}
\caption{Method overview.
(a) We patch the residual stream at the last prompt token after a given layer.
(b) For each period \(T\), we fit a ridge regression from the activation to the sine and cosine of \(2\pi n/T\) to measure how well we can decode the phase of the sum \(n\). A second ridge regression maps these Fourier coordinates back to the activation to identify the harmonic subspace. For \(T=5\), the two highlighted cells represent the two basis directions in \(Q\).
(c) We project the counterfactual activations onto \(Q\) and patch the counterfactual phase over the values that  \(Q\) takes for the original activation. We preserve the magnitude of the original activation.
(d) In the illustrated example, the clock before and after the patch. }
    \label{fig:method}
\end{figure}

\paragraph{Models.}
We pretrain 126M-parameter NanoChat models in bases 6, 7, 8, 9, and 10.
The models share an architecture, a training recipe, and a corpus in which
every number is rewritten in the model's base
(Appendix~\ref{app:reproducibility}). The corpus is web text with arithmetic
equations interleaved, so that, as in a pretrained language model, addition is
one of many things the model learns rather than its only task.
We compare the base-10 model with
Qwen3.5-9B-Base \citep{qwen2026qwen35} and replicate selected results in
Pythia-6.9B \citep{biderman2023pythia}.

\paragraph{Choice of bases.}
We choose five bases to compare the predictions of a residue account motivated by the Chinese Remainder Theorem (CRT) and a harmonic account.
The residue account predicts the full base period and, when the base factors into coprime integers greater than one, the periods corresponding to those factors.
The harmonic account predicts the full family of Fourier periods \(b/k\) for \(k=1,\ldots,\lfloor b/2\rfloor\).
In base-6, both accounts predict periods \(6\), \(3\), and \(2\).
In base-10, both predict periods \(10\), \(5\), and \(2\), and the harmonic account also predicts \(10/3\) and \(10/4\).

Base-7, base-8, and base-9 provide a sharper test because none has a nontrivial coprime factorization.
The residue account still predicts the full base period in each case.
The harmonic account also predicts \(7/2\) and \(7/3\) in base-7, \(4\), \(8/3\), and \(2\) in base-8, and \(9/2\), \(3\), and \(9/4\) in base-9.
All five models use a digit-level tokenizer, so we can study one answer digit at a time by supplying the correct preceding digits.

\paragraph{Fourier features and harmonic families.}
\label{sec:harmonic-families}
We study one answer digit at a time, supplying the correct preceding digits in the prompt (for example, to study the units digit of \(47+38\), we supply \texttt{47+38=8} and evaluate the prediction of \(5\)).
A Fourier feature with period \(T\) represents the sum \(n\) as a point on the unit circle,
\begin{equation}
    \phi_T(n) =
    \left(\cos\frac{2\pi n}{T},\, \sin\frac{2\pi n}{T}\right)^\top.
    \label{eq:fourier-variables}
\end{equation}
The angle \(2\pi n/T\), taken modulo \(2\pi\), is the feature's \emph{phase}.
Two sums have the same phase exactly when their difference is an integer multiple of \(T\).

For the units digit in base \(b\), we test the \emph{harmonic family} with periods \(b/k\) for \(k=1,\ldots,\lfloor b/2\rfloor\).
Each time the sum increases by one, the phase of harmonic \(k\) advances by \(2\pi k/b\).
The \emph{fundamental} (\(k=1\)) therefore completes one cycle every \(b\) units.
Harmonics \(k\) and \(b-k\) trace the same circle in opposite directions: their cosine coordinates agree and their sine coordinates differ only in sign.
In base-10, the units family has periods \(10\), \(5\), \(10/3\), \(10/4\), and \(2\).
Moving one digit position to the left multiplies each period by the base, e.g., the tens family has periods \(100\), \(50\), \(100/3\), \(25\), and \(20\).

\paragraph{Patching the Fourier features.}
For each period \(T\), we fit a ridge regression from the Fourier coordinates of the sum to the residual stream activation to identify the subspace associated with that harmonic (\cref{fig:method}b).
We fit the harmonics from shortest to longest period, projecting out the directions already assigned to shorter periods before constructing an orthonormal basis \(Q\) for each new subspace.
This lets us patch one harmonic without changing the coordinates of the others at the intervention site.

To patch a harmonic, we project the original and counterfactual activations onto \(Q\) and replace the original phase with the counterfactual phase without altering the magnitude (\cref{fig:method}c).
For the period-\(2\) feature, the subspace is one-dimensional, so this amounts to patching the counterfactual sign.
We write the change back into the original activation and measure its effect on the predicted digit.
We apply the same procedure to control periods outside the harmonic family.
Appendix~\ref{app:method-details} gives the fitting and patching details.

\section{Patching Fourier Harmonics of Different Numeral Bases}
\label{sec:radix-harmonics}

We patch each base's units and next-position families after layer 7 in the
five NanoChat models, on 1,500 initially correct cases per base and position
(Appendix~\ref{app:radix-systematic}).

\begin{figure}[t]
    \centering
    \makebox[\linewidth][c]{\includegraphics[width=1.04\linewidth]{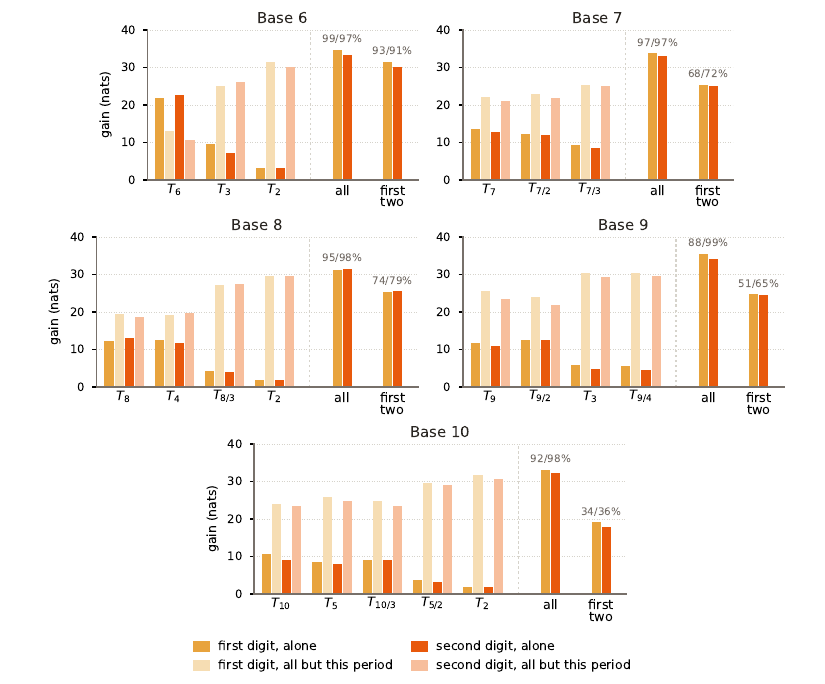}}
\caption{Patching the full harmonic family makes the counterfactual digit the model's top prediction in \(88.1\)--\(99.5\%\) of cases across the five bases and two digit positions.
We patch after layer~7 on \(1{,}500\) initially correct cases per base and position. The first digit is the units digit, and the second is the digit immediately to its left.
For each harmonic, the dark bar shows the increase in the counterfactual digit's logit margin from patching that harmonic alone. The light bar shows the increase from patching all other harmonics in the family. If their effects add, the two bars sum to the increase from patching the full family (\emph{all}).
\emph{First two} shows the increase from patching \(k=1\) and \(k=2\) together. Percentages give the fraction of cases in which the model predicts the counterfactual digit.}
    \label{fig:radix-fans}
\end{figure}

\begin{figure}[t]
    \centering
    \includegraphics[width=0.95\linewidth]{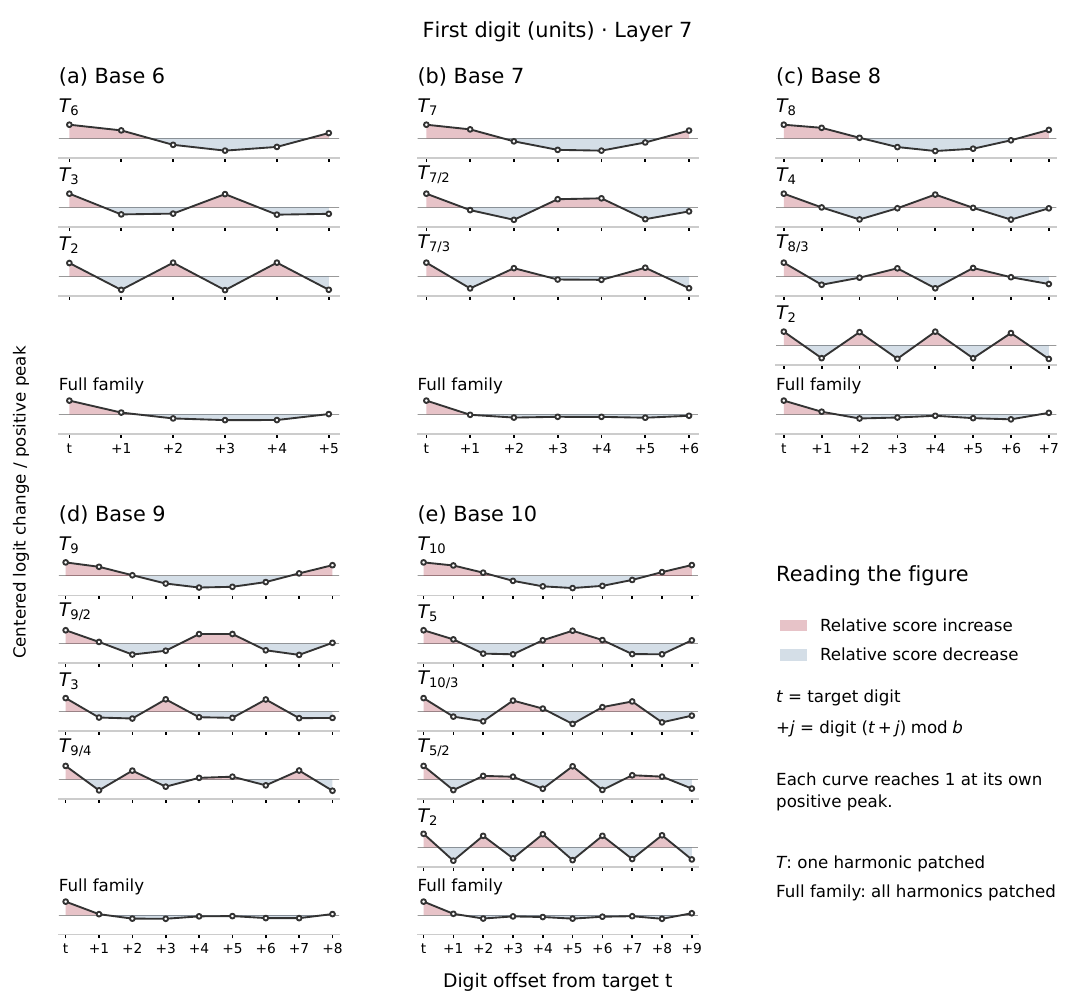}
    \caption{Patching a native harmonic produces the largest increases in units-digit logits for digits that share the counterfactual phase. We patch after layer~7 on \(1{,}500\) cases per base. For each case, we center the logit changes across digits and align them to the counterfactual digit \(t\) before averaging. The horizontal axis gives the digit offset from \(t\), taken modulo the base. In the appendix, \Cref{fig:native-control,fig:native-control-next} show native and non-native periods on a common scale.}
    \label{fig:harmonic-writes}
\end{figure}
\paragraph{Patching the full harmonic family gives the strongest control over the predicted digit.}
After layer~7, we patch the units and next-position families on \(1{,}500\) initially correct cases per base and position. We measure how often the counterfactual digit becomes the model's top prediction and how much its logit margin over the original digit increases. We patch each harmonic alone, all harmonics except one, the first two harmonics (\(k=1,2\)), and the full family (\cref{fig:radix-fans}).
Patching the full family produces the counterfactual digit in 88.1--99.5\% of cases across the five bases and two positions (\cref{tab:radix-controls}). The early harmonics are usually stronger.

\paragraph{Harmonics with non-integer periods can have effects as large as those with integer periods.}
In base-10, patching period \(10/3\) alone raises the counterfactual units digit's centered logit by \(4.9\) nats on average, compared with \(4.4\) nats for period \(5\) (\cref{fig:harmonic-writes}). In base-7, patching periods \(7/2\) and \(7/3\) individually raises the counterfactual digit's centered logit by \(6.8\) and \(5.3\) nats, respectively. Base-7 has no nontrivial coprime factorization, yet both non-integer harmonics make substantial contributions to its digit predictions. An account based on the base period and its coprime factors alone misses these effects.

\paragraph{Each harmonic favors the digits that share the counterfactual phase.}
\label{sec:harmonic-shapes}
Patching a harmonic produces a periodic pattern across the units-digit logits (\cref{fig:harmonic-writes}). For example, when the counterfactual digit is \(7\) in base-10, patching period \(5\) produces peaks at \(2\) and \(7\), while patching period \(2\) favors all odd digits. In base-7, each harmonic assigns a distinct phase to every digit, and each patch produces a single peak at the counterfactual digit. Patching the full family produces a single peak in every base. We find the same patterns at the next digit position (\cref{fig:harmonic-writes-next}).

\paragraph{Non-native periods have little effect on digit predictions.}
\label{sec:radix-steering}
In each base, we fit and patch a set of control periods outside the native harmonic family using the same procedure. Patching all control periods together produces that digit in only \(0.3\)--\(1.7\%\) of cases (\cref{tab:radix-controls}). Individual control subspaces show little evidence of encoding the phase of their fitted period (held-out \(R^2 \leq 0.015\)), and patching them produces no logit pattern corresponding to that period at either digit position (\cref{fig:native-control,fig:native-control-next}). The increase in logit margin correlates with the subspace's overlap with the native family (Pearson \(r=0.80\)--\(0.94\) within each base; Appendix~\ref{app:radix-controls}). In base-7, for example, the parity of the sum is well defined even though period \(2\) falls outside the native harmonic family. After we remove overlap with that family, patching the period-\(2\) subspace changes none of the \(1{,}500\) units-digit predictions at layer~7.
\begin{figure}[t]
    \centering
    \includegraphics[width=\linewidth]{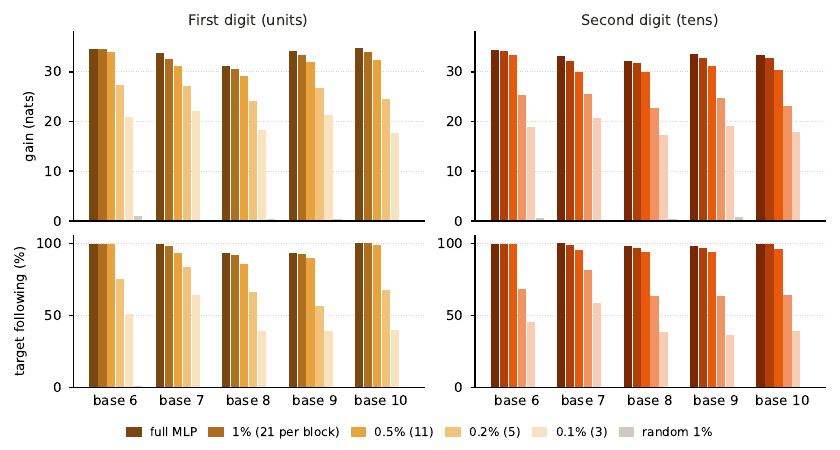}
    \caption{Patching the top MLP neurons per layer, selected by the Fourier harmonics they write. We patch all eight layers at once. The top row shows the increase in the counterfactual digit's logit margin over the original digit. The bottom row shows how often the model predicts the counterfactual digit. The left column shows the units digit and the right column shows the next digit.}
    \label{fig:mlp-steer-bases}
\end{figure}

\section{Patching MLP Neurons that Write to Fourier Features}
\label{sec:radix-mlp-carry}

Patching the residual stream showed that the Fourier harmonics of each base determine which digit the model predicts. We now use those harmonics to identify which MLP neurons write them. We then examine how these neurons update the representation of the next digit when addition requires a ``carry'' operation, e.g., in \(14_7 + 3_7 = 20_7\) the units digits sum to seven and the carry increments the next digit from \(1\) to \(2\).

\paragraph{Selecting and patching MLP neurons.}
Each MLP neuron contributes \(z_i(x)w_i\) to the residual stream, where \(z_i(x)\) is its scalar activation on input \(x\) and \(w_i\) is its output vector. We select neurons using two properties of this contribution. For each harmonic, we measure how much of the neuron's activation varies with the harmonic and how strongly its output vector projects onto the corresponding residual-stream subspace \(Q_T\). For example, a neuron can write the base-10 parity feature if its activation differs between even and odd sums and its output vector projects onto the parity direction.

In each of our five pretrained models, we combine these two measurements into a score for each neuron and harmonic. Within each layer, we normalize the scores for each harmonic and sum them over the harmonic family of the digit being predicted (Appendix~\ref{app:radix-carry-mlp}). We rank neurons on the fitting data, then test them on held-out pairs of addition problems. At the token preceding the answer digit, we replace each selected neuron's activation with its value from the counterfactual problem and let the MLP apply its usual output projection.
We evaluate each selection procedure against patching all MLP neurons in the same model.

\paragraph{Patching a sparse set of MLP neurons controls the predicted digit.}
\label{sec:radix-mlp}
Across all five pretrained models and both digit positions, patching the top \(1\%\) of neurons per layer recovers 96--100\% of the increase in the counterfactual digit's logit margin over the original digit obtained by patching every MLP neuron (\cref{fig:mlp-steer-bases}). We patch all eight layers at once, selecting the top 21, 11, 5, or 3 of the 2,048 neurons in each layer. The top 11 neurons (\(0.5\%\)) recover 91--98\% of the full-MLP margin increase, and the top 3 (\(0.1\%\)) recover 51--65\%. Patching a random \(1\%\) has almost zero effect.
Ranking neurons separately for the units digit and the next digit selects many of the same neurons. At layer~7, the two sets share 17--20 of their top 21 neurons across the bases (Appendix~\ref{app:radix-carry-mlp}).

\begin{figure}[t]
    \centering
    \includegraphics[width=\linewidth]{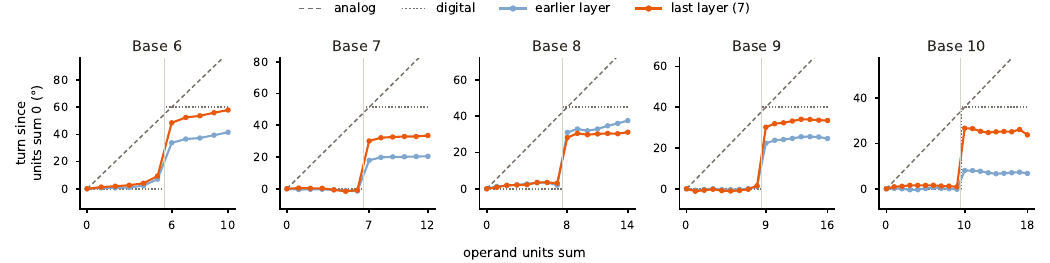}
    \caption{In all five models, the phase of the next digit's fundamental harmonic changes little before the carry and shifts when the units digits sum to \(b\) or more. We measure the phase in the residual stream just before the model predicts the next digit, relative to its phase at a units sum of zero. Each panel shows the final layer (layer~7) and one earlier layer (layer~6 in base-6 and layer~5 in the other bases). The reference curves show a gradual change of \(360^\circ/b^2\) per unit and a single step of \(360^\circ/b\) at the carry.}
    \label{fig:carry-bases}
\end{figure}

\begin{figure}[t]
    \centering
    \includegraphics[width=\linewidth]{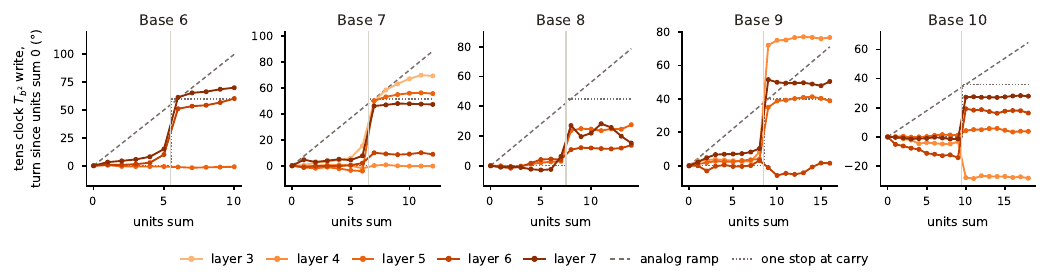}
    \caption{The selected MLP neurons change what they write to the next digit's fundamental harmonic at the carry. Each curve shows the combined contribution of the 21 neurons selected for that digit in one layer. We project their contribution onto that layer's period-\(b^2\) plane and plot its angle relative to the angle at a units sum of zero. We omit layers where the harmonic decodes poorly (\(R^2 < 0.5\)) or the projected contribution is small (below 20\% of the largest magnitude in that model).}
    \label{fig:gears-trained}
\end{figure}

\paragraph{A carry shifts the phase of the next digit's fundamental harmonic.}
\label{sec:radix-carry}
Consider the base-10 sums \(24+14=38\), \(24+15=39\), and \(24+16=40\). The tens digit stays at \(3\) as the units sum increases from \(8\) to \(9\), then changes to \(4\) when the units sum reaches \(10\). Does the representation of the tens digit shift gradually as the units sum increases, or does it shift at the carry? In each base, we hold the higher digits of both operands fixed and vary the sum of their units digits. Just before the model predicts the next digit, we measure the phase of its fundamental harmonic, which has period \(b^2\). In all five models, the phase changes little before the carry and shifts toward the next digit when the units sum increases from \(b-1\) to \(b\) (\cref{fig:carry-bases}). We also measure the phase of the contribution that the selected MLP neurons write to this harmonic (\cref{fig:gears-trained}). Their contributions change at the carry, and the size and direction of the shift vary across layers.

\input{ffn_population}

\section{Related Work}
\label{sec:related-work}

\paragraph{Algorithms learned from arithmetic.}
Studies of models trained on arithmetic have recovered Fourier algorithms
for modular addition and examined how architecture and training affect
which frequencies contribute
\citep{NandaGrok,zhong2023pizza,ding2024survival,furuta2024interpreting,mccracken2025uncovering}.
Work on multidigit addition and subtraction traces how circuits combine
computations across digit positions
\citep{quirke2024understanding,quirke2025subtraction}.

\paragraph{Numerical reasoning in pretrained language models.}
Pretrained language models learn periodic representations of cyclic concepts \citep{engels2025not,DBLP:conf/naacl/LevyG25} and use Fourier features with periods tied to base-10 notation to represent numbers and perform arithmetic \citep{zhoufourier,kantamnenihelix,kadlcik2025pretrained,fu2026convergentevolutiondifferentlanguage,feucht2026arithmetic}.
In concurrent work, \citet{fu2026convergentevolutiondifferentlanguage} train models on six-digit addition in base-10, base-15, and base-16. They decode integer remainders from number embeddings and appeal to the Chinese Remainder Theorem to account for the residues they observe in base-10 and base-15. In both bases, the embedding spectra also show peaks at non-integer periods in the harmonic family. We patch each harmonic to test how it contributes to the model's digit prediction.
Fourier features have also been used to construct number embeddings for precise numerical representations in language models \citep{zhou2025fone}.
Other studies identify how MLP neurons contribute to arithmetic predictions \citep{stolfo-etal-2023-mechanistic,yanivheuristics,baeumel2025digit} and relate the carry operation to the geometry of learned number representations \citep{wen2026shape}.

\paragraph{Training data and representation geometry.}
Correlations and symmetries in training data shape the geometry of learned
representations
\citep{saxe2019mathematical,korchinski2025emergence,karkada2026symmetrylanguagestatisticsshapes,prieto2026correlations}.
Such geometry can encode relations between concepts and support operations
such as counting
\citep{engels2025not,parkhierarchical,park2025,gurnee2025when,sarfati2026shapebeliefsgeometrydynamics,wurgaft2026manifoldsteeringrevealsshared}.

\paragraph{Causal analysis of neural network internals.}
Causal mediation analysis and causal abstraction use interventions on
internal states to test their role in a model's behavior
\citep{vig2020,finlayson-etal-2021-causal,meng2022,stolfo-etal-2023-mechanistic,Mueller2026,Geiger2026,Geiger-etal:2023:DAS,boundlessdas,geiger2025causalabstractionunderpinscomputational}.
Our phase patches build on interventions that use the geometry of a
representation to control model predictions
\citep{engels2025not,kantamnenihelix,gurnee2025when,sarfati2026shapebeliefsgeometrydynamics,wurgaft2026manifoldsteeringrevealsshared}.
Algebraic analysis and equivariance also help recover explicit algorithms
from trained networks \citep{lutz2025numerical,lutz2026symmetry}.

\section{Conclusion}
\label{sec:conclusion}

The sum of two numbers is the same in every base, yet changing how numbers are written changes which features a language model uses to add them. Across all five models, the numeral base present in training data determines the Fourier features used to represent numbers that are created by a sparse set of MLP neurons. In Qwen, the tens phase can also sit between two digits in proportion to the units sum, a state that a one-hot code for each digit cannot represent. These results give us a starting point for understanding how pretraining data shapes the representations and computations a language model learns.

\section*{Limitations}
We identify Fourier features that causally affect digit predictions and MLP neurons that write to them. Tracing the full computation from operands to answer remains open. Our patches replace each harmonic's phase with the phase from a counterfactual example. How digit logits vary at intermediate angles remains untested. We identify the harmonic family in each pretrained model, but when and how these features emerge during training remains open.

The main base-10 model received more addition equations during pretraining than the models trained in bases 6 through 9. The base-10 model trained on the matched corpus learned the same harmonic family, though patching it had a weaker effect on digit predictions (Appendices~\ref{app:radix-deletion} and~\ref{app:radix-carry-mlp}).

Our main interventions target layers near the output. The cross-position control uses earlier runs with uncentered activations in base-7 and base-8. Target-following measures only whether the counterfactual digit becomes the model's top prediction. Several reported intervals are exploratory and unadjusted for multiple comparisons.

\subsection*{Code availability}

Our code is available at {\small\url{https://github.com/AlperYildirim1/numeral-base-fourier}}.

\subsection*{Acknowledgments}

This research was supported in part by Open Philanthropy.
We thank Venkatesh Saligrama for introducing the first two authors.

\setlength{\bibsep}{6pt plus 1pt minus 2pt}
\input{main.bbl}

\clearpage
\raggedbottom
\appendix

\input{appendices}

\end{document}

%% file: ffn_population.tex
\begin{figure}[t]
    \centering
    \includegraphics[width=0.8\linewidth]{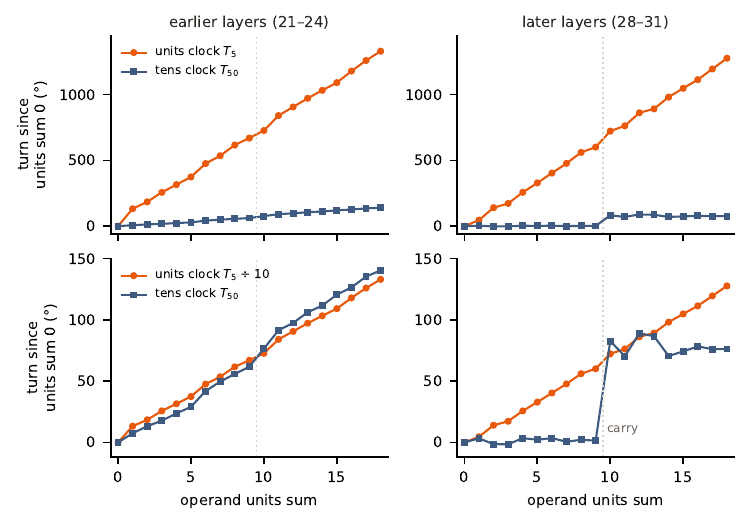}
    \caption{In Qwen, the tens phase advances gradually with the sum of the units digits in earlier layers (left) and shifts at the carry in later layers (right). We sum the selected MLP neurons' contributions across layers~21--24 or 28--31 and project them onto the period-\(5\) units and period-\(50\) tens planes fitted at layer~27. Each curve shows how far the phase has advanced since a units sum of zero, averaged over four held-out contexts. The top row shows both phases on the same scale. The bottom row divides the change in the units phase by ten so that the two curves coincide when the tens phase advances at one tenth its rate.}
    \label{fig:gears}
\end{figure}

\section{Extending the Analysis to Qwen3.5-9B-Base}
\label{sec:qwen-dynamics}
\label{sec:ffn-population}

We next study how Qwen3.5-9B-Base adds two six-digit numbers. As in our five pretrained models, we supply the correct digits preceding the digit of interest and patch the activation at the last token.

\paragraph{Patching the full harmonic family controls the predicted digit.}
\label{sec:qwen-shared}
We test the units, tens, and hundreds digits separately. For each position, we patch the counterfactual phase of every harmonic in that digit's family after the final layer. Qwen predicts the counterfactual digit in 99--100\% of cases across the three positions. At the final layer, the increase in the counterfactual digit's logit margin is close to the sum of the increases from patching each harmonic alone, while in earlier layers the full family can have a larger effect (Appendix~\ref{app:qwen-interactions}).

\paragraph{Patching neurons selected by the harmonics they write controls the units digit and the carry.}
\label{sec:mlp-units}
For each neuron, we measure how its activation varies with each harmonic of the sum as we vary the two operands' units digits. We use a two-dimensional Fourier transform to estimate this variation and project the neuron's output vector onto the corresponding harmonic subspace (Appendix~\ref{app:ffn-population}). For example, one neuron in layer~23 combines information about the parity of the two operands and accounts for more than half of that layer's net contribution to the parity feature. The neurons selected for the units digit make up less than 1\% of the MLP neurons in the layers we patch. Patching their activations makes Qwen predict the counterfactual units digit on 94\% of held-out pairs. Random sets of the same size produce the counterfactual digit on none of these pairs (\cref{tab:ffn-population-intervals}).

We select a second set of neurons by their contributions to the tens harmonics. To test whether patching these neurons transfers the carry, we hold the higher operand digits fixed and choose pairs with the same answer units digit. For example, when the units digits sum to \(7\) in one problem and \(17\) in the other, both answers end in \(7\), and the carry increases the tens digit by one. Patching the selected neurons' activations before the tens digit makes Qwen predict the counterfactual tens digit on every held-out pair (Appendix~\ref{app:mlp-carry}).

\paragraph{The tens phase advances gradually in earlier layers and shifts at the carry in later layers.}
\label{sec:carry-phase}
\label{sec:mlp-carry}
In our five pretrained models, the phase encoding the next digit changes little until the units sum reaches the base (\cref{sec:radix-carry}). To see how this pattern develops in Qwen, we again hold the higher operand digits fixed and vary the sum of the units digits. Just before Qwen predicts the tens digit, we measure the contributions of the neurons selected for that digit to two Fourier features, the units harmonic with period \(5\) and the tens harmonic with period \(50\) (\cref{fig:gears}).

In earlier layers, both phases advance as the units sum increases, even before a carry occurs. The tens phase advances at about one tenth the rate of the units phase, as their periods predict. In later layers, the units phase continues to advance with each increase in the units sum. The tens phase stays nearly constant through a units sum of \(9\), then shifts toward the next tens digit when the units sum reaches \(10\). By layer~30, all five tens harmonics in the residual stream shift in the direction expected for a one-digit increment (\cref{fig:carry}a,b).

%% file: main.bbl
\newcommand{\SortNoop}[1]{}

%% file: appendices.tex
\section{Fitting and Patching Fourier Features}
\label{app:fitting}

\subsection{Fitting, Patching, and Scoring}
\label{app:method-details}
\label{sec:fitting}

\paragraph{Fitting the subspaces.}
We fit two ridge regressions for each period \(T\). The first measures
how well we can decode the phase of the sum \(n\) from the residual stream.
The second identifies the directions to patch. Let \(h\in\mathbb R^D\)
be the activation after a given layer at the token before the digit of
interest. We use both coordinates of \(\phi_T(n)\) in
\cref{eq:fourier-variables} except at \(T=2\), where the sine is always zero.
We fit
\begin{equation}
    \phi_T(n)\approx Bh+a,\qquad
    h\approx W\phi_T(n)+\mu,\qquad
    Q=\operatorname{orth}\!\left[(I_D-P)W\right].
    \label{eq:fourier-fits}
\end{equation}
For \(r\) coordinates, \(B\in\mathbb R^{r\times D}\) and
\(W\in\mathbb R^{D\times r}\). We penalize their squared Frobenius
norms (\(\alpha=1\)) and leave the intercepts \(a\) and \(\mu\)
unpenalized. We report mean \(R^2\) across coordinates on held-out sums.

We fit harmonics from shortest to longest period. At each step, \(P\)
projects onto the subspaces already fitted, so patching the new subspace
leaves the others unchanged. At the digit to the left of units, we also
protect the units fundamental \(T_b\). We set \(P=0\) when no directions
are protected.

We apply \(I_D-P\) twice for numerical stability. The columns of \(Q\)
are the left singular vectors of the projected matrix with singular values
above \(\max(10^{-10},10^{-6}\sigma_{\max})\), where \(\sigma_{\max}\)
is the largest singular value of \(W\) before projection.
Appendix~\ref{app:radix-systematic} specifies the cutoff for NanoChat.

\paragraph{Patching the phase.}
We pair problems whose answers differ at the digit of interest and match
on the answer prefix, lower digits, and incoming carry. We project the
original and counterfactual activations onto \(Q\), giving
\(z_o=Q^\top h_o-c\) and \(z_c=Q^\top h_c-c\). We use \(c=Q^\top\mu\)
for centered patches and \(c=0\) for uncentered patches. We then set
\begin{equation}
    \widetilde h_o=h_o+Q\left(\|z_o\|_2\frac{z_c}{\|z_c\|_2}-z_o\right).
    \label{eq:phase-target}
\end{equation}
This replaces the phase (the sign for period \(2\)) and keeps the
original magnitude. The orthogonal complement stays fixed.
To patch several harmonics, we compute each change from \(h_o\) and
add the changes without amplification \citep[cf.][]{feucht2026arithmetic}.

\paragraph{Scoring a patch.}
We measure how often the target digit \(t\) becomes the top prediction
over the full vocabulary (\emph{target following}) and how much its
logit margin over the original digit \(s\) increases. With \(\ell_S(d)\)
the logit of digit \(d\) after patching the harmonics in \(S\), we define
\begin{equation}
    m(S)=\ell_S(t)-\ell_S(s),\qquad
    \Delta m(S)=m(S)-m(\varnothing).
    \label{eq:steering-evaluation}
\end{equation}
Holding \(s,t\) fixed, we compare the gain from patching \(k\) alone,
\(\Delta m(\{k\})\), with the loss from leaving it out of family \(F\),
\(\Delta m(F)-\Delta m(F\setminus\{k\})\). If effects add,
\(\Delta m(S)=\sum_{k\in S}\Delta m(\{k\})\). We also examine the logits
of all digits sharing a phase. Appendix~\ref{app:pythia} adapts this
score to Pythia's single-token answers.

\subsection{Which Digits Share a Phase?}
\label{app:phase-math}

In base-10, period \(5\) gives \(2\) and \(7\) the same phase. Period
\(2\) distinguishes them by parity. When do several phases together
identify a digit?

Let \(d\) be the digit with place value \(p=b^j\), starting at \(j=0\)
for units. Write the sum as \(n=bpq+pd+r\), with higher digits \(q\)
and lower digits \(0\leq r<p\). Changing only \(d\) shifts the phase by
\begin{equation}
    \Delta\theta_{bp/k}
    =\frac{2\pi k\,p\,\Delta d}{bp}
    =\frac{2\pi k\,\Delta d}{b}\pmod{2\pi}.
    \label{eq:place-phase-separation}
\end{equation}
Adjacent digits are separated by \(2\pi k/b\) at every position.
The lower digits add the same offset \(2\pi kr/(bp)\) to all candidates.
Two digits share a phase exactly when \(k(d-d')\equiv0\pmod b\), so
harmonic \(k\) determines \(d\) modulo \(b/\gcd(k,b)\).

The phases identify \(d\) uniquely if and only if the least common multiple of
these moduli equals \(b\). In base-10, \(\operatorname{lcm}(2,5)=10\).
In base-8, periods \(2\) and \(4\) leave \(t\) and \(t+4\) indistinguishable.
In base-7, each harmonic alone identifies the digit, yet patching it
alone need not make the model predict that digit (\cref{fig:radix-fans}).

\section{Addition in Qwen3.5-9B-Base}
\label{app:qwen}

We give Qwen two six-digit numbers to add, supply the correct answer
prefix, and intervene at the token before the digit of interest.

\subsection{How the Effects of Harmonics Change Across Layers}
\label{app:qwen-interactions}
\label{sec:qwen-layer-interactions}

Do the effects of patching individual harmonics add? We test the units,
tens, and hundreds digits after each layer from 21 to 31 on 800 initially
correct examples per position (Appendix~\ref{app:factorial}).

\begin{figure}[H]
    \centering
    \begin{minipage}[t]{0.55\linewidth}\vspace{0pt}
        \centering
        \includegraphics[width=\linewidth]{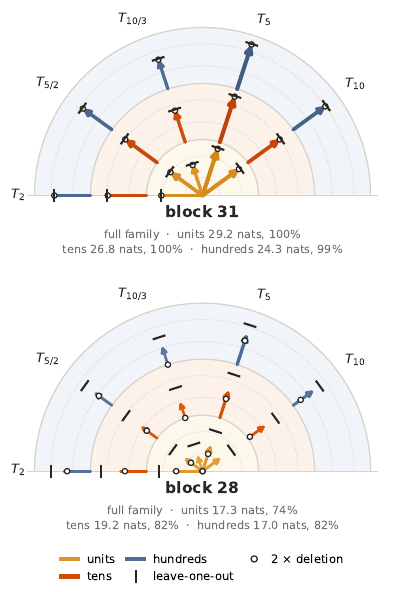}
    \end{minipage}\hfill
    \begin{minipage}[t]{0.42\linewidth}\vspace{0pt}
        \centering
        \includegraphics[width=\linewidth]{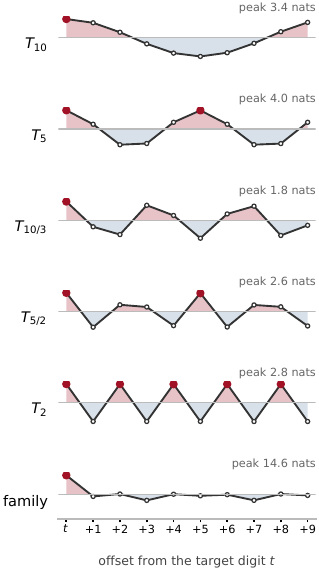}
    \end{minipage}
    \caption{Each spoke shows harmonic \(k\) at \(k/10\) of a turn. The arrow shows
    the gain from patching it alone, the tick the loss from leaving it out,
    and the open circle twice the margin change from deleting it. Distances
    scale with the square root of the gain in nats. Ticks coincide with
    arrowheads at layer~31 (top) and extend beyond them at layer~28 (bottom).
    At layer~28, deleting \(T_{10}\) or \(T_{10/3}\) alone has little effect
    on the units margin, so the circles lie near the center. The right panel
    shows which units digits each harmonic favors at layer~31 (\cref{fig:qwen-writes-all}).}
    \label{fig:qwen-fans}
\end{figure}

\paragraph{At the final layer, the effects are approximately additive.}
After layer~31, patching all five harmonics increases the counterfactual
digit's logit margin by 24.3--29.2 nats and makes it the top prediction in
99--100\% of cases. At all three positions, the loss from leaving a
harmonic out nearly equals the gain from patching it alone
(\cref{fig:qwen-fans,tab:qwen-fans}).

\begin{figure}[H]
    \centering
    \includegraphics[width=\linewidth]{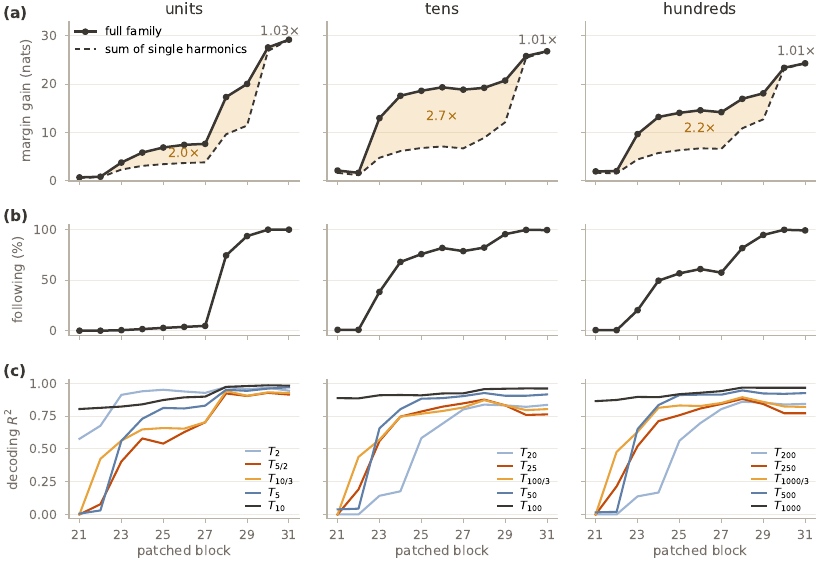}
    \caption{We can decode the units harmonics several layers before patching them
    reliably changes the prediction. (a) Joint gain and sum of individual
    gains. Labels give their ratio at layers~26 and~30. (b) Target following
    for the full family. Panels (a) and (b) use 800 pairs per position.
    (c) Held-out \(R^2\) of each harmonic on 4,000 evaluation examples.
    We fit separate probes at each layer.}
    \label{fig:layer-additivity}
\end{figure}

\paragraph{In earlier layers, the joint effect is larger.}
After layer~28, the five harmonics together increase the margin by
17.0--19.2 nats, 1.6--2.2 times the sum of their individual gains.
Qwen predicts the counterfactual digit in 74--82\% of cases. Across
layers~23--29, the ratio reaches 2.0 for units and 2.9 for tens
(\cref{fig:layer-additivity}a).

\subsection{Comparing Individual and Joint Patches}
\label{app:factorial}

\paragraph{Fitting and evaluation.}
For the layer comparison in Appendix~\ref{sec:qwen-layer-interactions},
we fit the harmonic subspaces on 4,000 initially correct examples
and evaluate decoding on 4,000 further examples with disjoint sums.
For each position, we select 800 initially correct inputs from the
evaluation set, balancing four operand groups, all ten original digits,
and shifts of \(1,3,7\), or \(9\) modulo \(10\). Within each pair, the
answer prefix, lower digits, and incoming carry agree.

At each layer, we fit the periods \(2,5/2,10/3,5,10\) multiplied by
the place value, in that order (Appendix~\ref{app:method-details}).
We protect \(T_{10}\) at tens and \(T_{100}\) at hundreds. We patch
each harmonic alone, each subset of four, and all five together,
preserving the original magnitude in each centered subspace.

\paragraph{Checks on the intervention.}
Patching each input with itself reproduces the full vocabulary logits
exactly. Summing the patches before orthogonalizing the subspaces changes
the joint gain by at most 1 nat at every layer and position.

We estimate the difference between the joint gain and the sum of the
individual gains with 2,000 paired bootstrap samples. The intervals
exclude zero at layers~21--30. At layer~31 the difference is within
0.05 nats of zero. We report intervals without adjusting for multiple
comparisons.

The patches above act just before the model predicts a digit.
Appendix~\ref{app:extra-controls} tests whether the harmonics also
carry information at the operand tokens in Pythia and whether Qwen
can combine phases from two different problems.

\begin{figure}[H]
    \centering
    \includegraphics[width=0.69\linewidth]{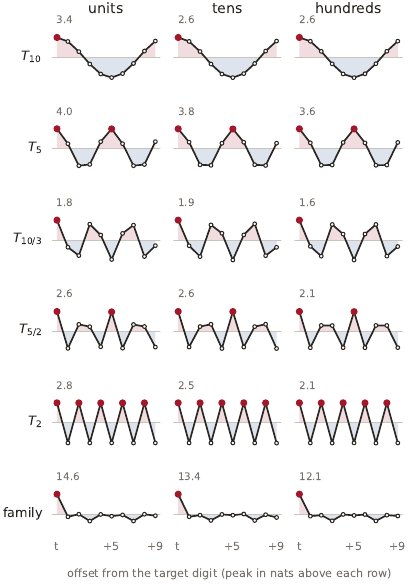}
    \caption{Patching a harmonic after layer~31 favors digits that share the target
    phase (red) at all three positions in Qwen (\(n=800\) per position).
    Each row shows the mean centered logit change divided by its value at
    the target digit \(t\), printed in nats above the row. The labels give
    periods for units. Multiply them by 10 for tens and 100 for hundreds.}
    \label{fig:qwen-writes-all}
\end{figure}

\begin{table}[H]
\centering
    \caption{Effects of patching Qwen's harmonics (\cref{fig:qwen-fans}, \(n=800\)
    per position). Each cell gives the gain from patching the harmonic
    alone, the loss from leaving it out, and twice the change from deleting
    it, in nats. Periods scale with place value. The last column gives the
    gain and twice the deletion effect for the full family.}
    \label{tab:qwen-fans}
\footnotesize
\setlength{\tabcolsep}{3pt}
\begin{tabular}{llcccccc}
\toprule
Layer & Position & $T_{10}$ & $T_5$ & $T_{10/3}$ & $T_{5/2}$ & $T_2$ & Family \\
\midrule
31 & units & 6.8 / 6.9 / 6.4 & 8.0 / 8.0 / 7.7 & 3.5 / 3.5 / 3.3 & 5.2 / 5.2 / 5.0 & 5.6 / 5.6 / 5.4 & 29.2 / -- / 29.2 \\
31 & tens & 5.2 / 5.2 / 5.0 & 7.6 / 7.6 / 7.3 & 3.8 / 3.8 / 3.5 & 5.2 / 5.2 / 5.0 & 5.0 / 5.0 / 4.8 & 26.8 / -- / 26.7 \\
31 & hundreds & 5.3 / 5.3 / 5.1 & 7.2 / 7.2 / 7.0 & 3.2 / 3.2 / 3.0 & 4.3 / 4.3 / 4.1 & 4.3 / 4.3 / 4.2 & 24.3 / -- / 24.2 \\
\midrule
28 & units & 1.7 / 4.1 / -0.2 & 2.5 / 5.6 / 1.0 & 0.9 / 2.5 / -0.2 & 1.7 / 4.3 / 0.7 & 2.7 / 6.0 / 2.2 & 17.3 / -- / 9.0 \\
28 & tens & 1.6 / 3.7 / 0.0 & 2.8 / 6.6 / 1.3 & 0.9 / 3.1 / -0.2 & 1.4 / 4.7 / 0.5 & 2.1 / 6.5 / 1.5 & 19.2 / -- / 10.5 \\
28 & hundreds & 2.2 / 3.4 / 0.3 & 3.5 / 5.5 / 2.0 & 1.3 / 2.6 / -0.0 & 1.7 / 3.6 / 0.8 & 2.2 / 5.0 / 1.7 & 17.0 / -- / 10.5 \\
\bottomrule
\end{tabular}
\end{table}

\subsection{Which MLP Neurons Control the Units Digit?}
\label{app:ffn-population}

Patching 985 of the \(11\times12{,}288\) MLP neurons in layers~21--31
(0.73\%) makes Qwen predict the counterfactual units digit on 348 of
372 held-out pairs. Three random sets of the same size produce that
digit on none of the pairs (\cref{tab:ffn-population-intervals}).

\paragraph{Selecting neurons.}
We fix the higher digits of both operands and vary their units digits
over a \(10\times10\) grid. We use four settings of the higher digits
(contexts 0--3) to select neurons and four others (4--7) to evaluate them.

Increasing either operand by one advances a harmonic of the sum by
the same angle. We therefore take the two-dimensional Fourier transform
of each neuron's activation on the grid and use the coefficient at
frequency \((k,k)\). We multiply this complex coefficient by the
projection of the neuron's output vector onto the harmonic subspace.

For each harmonic in each layer, we rank neurons by the norm of their
contribution averaged over the four selection contexts. We take neurons
in order until their signed contributions account for 90\% of the net
coefficient or we reach 50 neurons. We then take the union across
harmonics. NanoChat uses a fixed number of neurons per layer
(Appendix~\ref{app:radix-carry-mlp}), so we compare each selection
with patching all MLP neurons in the same model.

\paragraph{Patching the selected neurons.}
We shift the answer's units digit by \(+7\bmod 10\), holding the
context, prefix, and incoming carry fixed. At each layer we replace
the selected entries of \(\operatorname{SiLU}(\mathrm{gate})\odot
\mathrm{up}\) with their values from the same counterfactual problem.
We repeat this for all 12,288 neurons per layer and three fixed random
sets drawn from the unselected neurons, matching counts per layer.
In each condition, self-patches reproduce the logits exactly on all
eight validation examples we checked.

\begin{table}[H]
\centering
\small
    \caption{Patching Qwen before the units digit on 372 pairs
    (\cref{fig:mlp-patching-full}a). Brackets give 95\% intervals from
    2,000 bootstrap samples of the four held-out contexts.}
    \label{tab:ffn-population-intervals}
\begin{tabular}{lrr}
\toprule
Population & Target-following (\%) & Margin gain (nats) \\
\midrule
Selected & 93.55 [86.56, 98.39] & 20.333 [19.850, 20.719] \\
Full MLP & 100.00 [100.00, 100.00] & 22.009 [21.392, 22.413] \\
Random 1 & 0.00 [0.00, 0.00] & 0.050 [0.013, 0.082] \\
Random 2 & 0.00 [0.00, 0.00] & 0.014 [0.003, 0.026] \\
Random 3 & 0.00 [0.00, 0.00] & 0.019 [0.012, 0.025] \\
\bottomrule
\end{tabular}
\end{table}

The selected neurons recover 92.4\% of the mean margin gain from patching
all MLP neurons. The paired difference is \(-1.676\) nats
(95\% interval \([-1.797,-1.555]\)). The ratio quantifies the change
in margin and leaves open how much of the computation these neurons
perform.

\paragraph{How one neuron combines the operands' parities.}
For neuron 1588 in layer~23, period \(2\) accounts for 99.818\% of
the power at frequencies \((k,k)\). Let \(G\) and \(U\) be the Fourier
transforms of \(\operatorname{SiLU}(\mathrm{gate})\) and \(\mathrm{up}\).
The terms \(G[5,0]U[0,5]+G[0,5]U[5,0]\) pair one operand's parity
with the other's. They account for 102.95\% of the held-out parity
coefficient because other terms partly cancel them. The phase is
consistent across all eight contexts. This supports an XOR-like
computation of parity without requiring an exact Boolean gate.

\subsection{How MLP Neurons Transfer the Carry}
\label{app:mlp-carry}

\paragraph{Patching the carry.}
We choose 360 pairs with the same answer units digit and opposite
carry states, as in \cref{sec:mlp-units}. Half introduce a carry and
half remove one. We hold the higher operand digits and answer prefix
fixed and use the same grid and split as in Appendix~\ref{app:ffn-population}.

We select neurons separately for the tens digit. Taking the union of
the top 50 for each tens harmonic in each layer gives 897 neurons
across layers~21--31 (0.66\%). We replace their gated activations
before the tens digit with the counterfactual values (\(\alpha=1\)).

\begin{figure}[H]
    \centering
    \includegraphics[width=\linewidth]{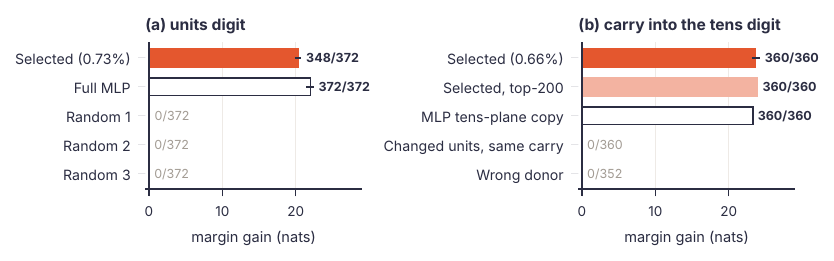}
    \caption{Patching MLP neurons in Qwen transfers (a) the units digit and (b) the
    carry into the tens digit. Bars show mean margin gains and counts give
    target following. Percentages refer to layers~21--31. Where shown,
    error bars give 95\% bootstrap intervals over contexts.}
    \label{fig:mlp-patching-full}
\end{figure}

Qwen predicts the counterfactual tens digit on all 360 pairs
(\cref{fig:mlp-patching-full}b). The mean gain is 23.597 nats (95\%
bootstrap interval over contexts \([23.107,24.207]\)). Selecting the
top 200 per harmonic or copying the full MLP contribution in the tens
subspaces also transfers the carry on all 360 pairs, with gains of
23.893 and 23.251 nats. Changing the units digit while keeping the
carry fixed produces the target on 0 of 360 pairs (\(-0.033\) nats).
Patching from the wrong input does so on 0 of 352 retained pairs
(\(-0.016\) nats).

\begin{figure}[H]
    \centering
    \includegraphics[width=\linewidth]{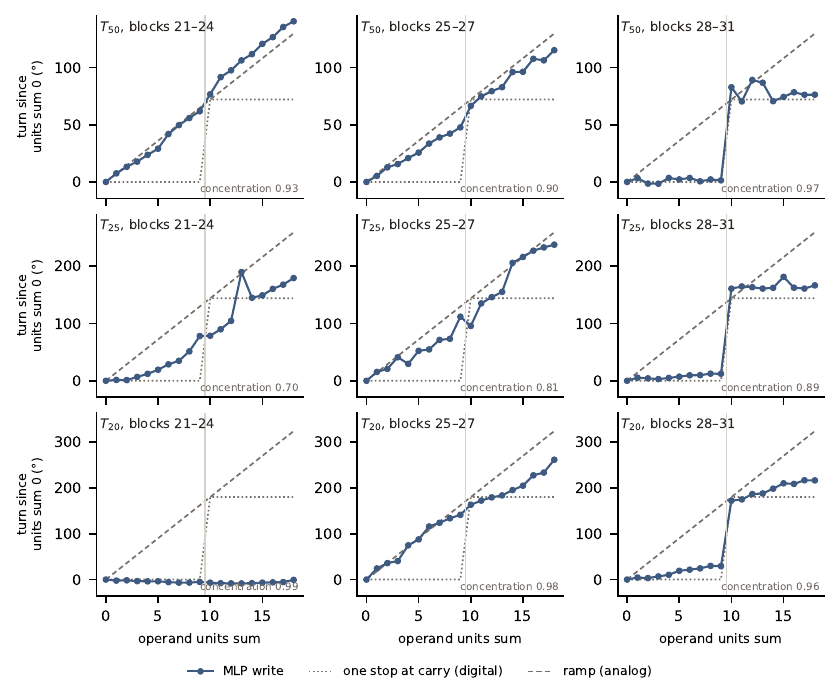}
    \caption{\(T_{50}\) advances gradually in layers~21--27. The early \(T_{25}\)
    phase varies across contexts (concentration 0.70). \(T_{20}\) changes
    little in layers~21--24 and advances gradually in layers~25--27
    (concentration 0.98). All three shift at the carry in layers~28--31.
    We use the layer-27 decoders and average over four held-out contexts
    as in \cref{fig:gears}.}
    \label{fig:qwen-tens-harmonic-writes}
\end{figure}

\paragraph{What the selected neurons write.}
For \cref{fig:gears,fig:qwen-tens-harmonic-writes}, we sum the selected neurons' contributions to
the residual stream across layers. We apply the linear decoders fitted
at layer~27 without adding an intercept so we can compare layers in
the same coordinates.

As the units sum increases from \(0\) to \(9\), the \(T_{50}\) phase
advances by \(62^\circ\) in layers~21--24, close to one tenth of the
\(T_5\) advance (\(67^\circ\) after division by ten). In layers~28--31,
the \(T_{50}\) phase stays within \(4^\circ\) of its initial value until
the units sum reaches \(10\), then shifts to \(70^\circ\)--\(89^\circ\)
above that value.

\paragraph{Phase advance per unit.}
We fit a circular slope over units sums in each held-out context,
weighting phases by their radii. Across layers~21--31, the slopes are
\(71.8^\circ\) per unit for \(T_5\) and \(7.3^\circ\) for \(T_{50}\).
The standard deviations across contexts are \(0.2^\circ\) and \(0.7^\circ\),
and the mean resultant lengths are 0.98 and 0.97. The ratio of mean
slopes is 9.8 with either the layer-27 or layer-31 decoders and
9.2--9.7 when we sum over layers~23--29.

For individual layers, we require a mean resultant length of at least
0.8 and a slope standard deviation of at most \(6^\circ\). These criteria
measure consistency across contexts independently of the expected slope.
At layer~27 both fits qualify. The \(T_5\) and \(T_{50}\) slopes are
\(71.59^\circ\) and \(7.59^\circ\) per unit, with mean resultant lengths
of 0.86 and 0.97. The ratio of mean slopes is 9.43 and the individual ratios vary by context.
These rates alone do not establish that one harmonic drives the other.

\begin{figure}[H]
    \centering
    \includegraphics[width=\linewidth]{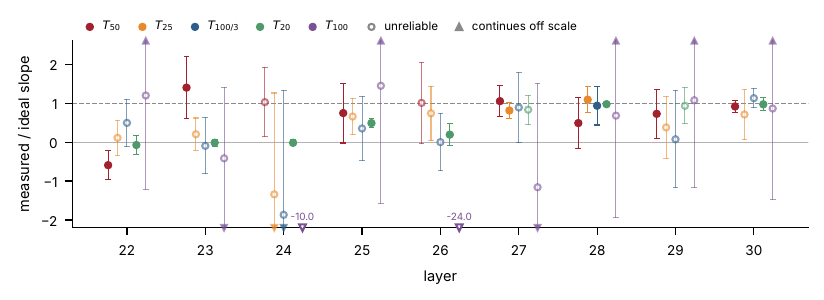}
    \caption{Phase advance per unit of the selected neurons' contribution to each
    tens harmonic in layers~22--30, divided by the ideal rate \(360^\circ/T\).
    Bars show one standard deviation across four held-out contexts. Open
    markers fall outside the thresholds in Appendix~\ref{app:mlp-carry} and triangles mark values or intervals
    outside the plotted range.}
    \label{fig:tens-write-slopes}
\end{figure}

\begin{figure}[H]
    \centering
    \includegraphics[width=\linewidth]{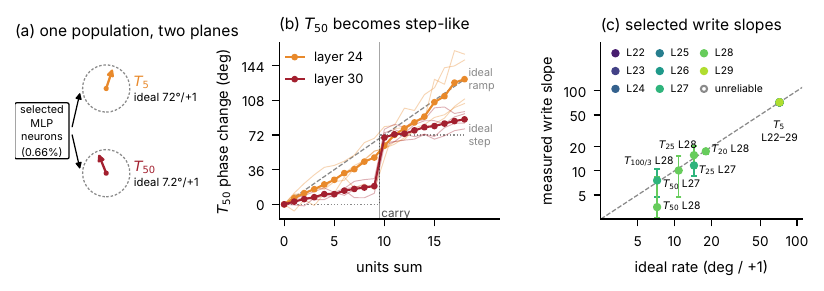}
    \caption{(a) The neurons selected for tens (0.66\% of MLP neurons in layers~21--31)
    write to both \(T_5\) and \(T_{50}\). (b) Residual \(T_{50}\) phase in four
    contexts (thin lines) and their mean (thick lines). The ideal curves are
    \(7.2^\circ u\) and \(72^\circ\mathbf{1}[u\geq10]\).
    (c) Measured and expected slopes of the neurons' contributions.
    Bars and markers follow \cref{fig:tens-write-slopes}.}
    \label{fig:coupled-clocks}
\end{figure}

\paragraph{The phase in the residual stream.}
In \cref{fig:coupled-clocks}b we unwrap the residual \(T_{50}\) phase over units sums \(u=0,\ldots,18\)
and subtract its value at \(u=0\) in each context. We average the four
curves equally without smoothing or rescaling. From layer~24 to layer~30,
the mean advance from \(9\) to \(10\) grows from \(12.33^\circ\) to
\(50.27^\circ\), while the mean advance over all other steps falls from
\(6.91^\circ\) to \(2.23^\circ\). Appendix~\ref{app:carry} compares the
carry across all five tens harmonics.

\subsection{How a Carry Changes the Tens Harmonics}
\label{app:carry}

Consider \(24+34=58\) and \(29+39=68\). The tens digits of the operands
sum to \(5\) in both problems, but only the second requires a carry.
If the tens harmonics encode the answer, their phases should differ by
one digit. Now compare \(24+44=68\) with \(29+39=68\). The carry makes
the answers equal, so the phases should agree.

We make both comparisons in Qwen on six-digit problems
(\cref{sec:carry-phase}). We match 900 pairs on the sum of the operands'
tens digits before the carry (\emph{local sum}), keeping the answer
prefix fixed. We match another 1,000 pairs on the final sum. Both designs
hold the units remainder fixed and exclude carries that change the tens
digit from \(9\) to \(0\).

\paragraph{Reading the phase.}
For each layer and period, we fit a linear map on 1,000 examples without
a carry and calibrate it on 1,000 others. We read the phase with
\(\operatorname{atan2}\) on the calibrated coordinates and take the
circular difference between the examples with and without a carry, in
that order. We bootstrap the 20 groups of pairs. We use the original
subspaces throughout. Orthogonalizing them preserves the transition for
\(T_{20}\) but changes when some other harmonics begin to shift.

\begin{figure}[H]
    \centering
    \includegraphics[width=0.95\linewidth]{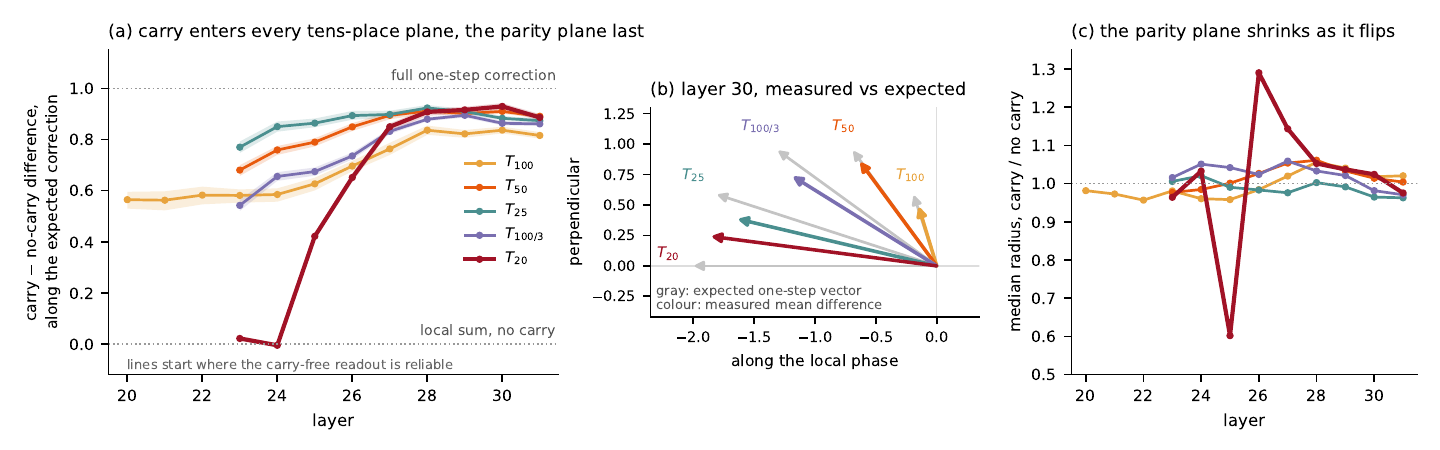}
    \caption{By layer~30, all five tens harmonics shift toward the next digit.
    (a) For pairs with the same local sum, we project the mean difference
    between carry and no-carry activations onto the expected change for a
    one-digit increment. A value of 1 indicates the full change.
    (b) Measured and expected vectors at layer~30. (c) Median radius with a
    carry divided by the median radius without one. Lines start when the
    carry-free readout cosine reaches 0.5. Bands show bootstrap intervals
    over groups of pairs.}
    \label{fig:carry}
\end{figure}

\paragraph{Comparing the observed and expected shifts.}
For pairs with the same local sum, we rotate both activations so that
the ideal phase of that sum lies on the positive \(x\)-axis. We divide
both by the layer's median radius on examples without a carry.
The ideal starting point is then \((1,0)\), and a one-digit increment
changes it by \((\cos\delta-1,\sin\delta)\), where
\(\delta=360^\circ\cdot10/T\) (\cref{tab:carry-phase}).

\begin{figure}[H]
    \centering
    \includegraphics[width=\linewidth]{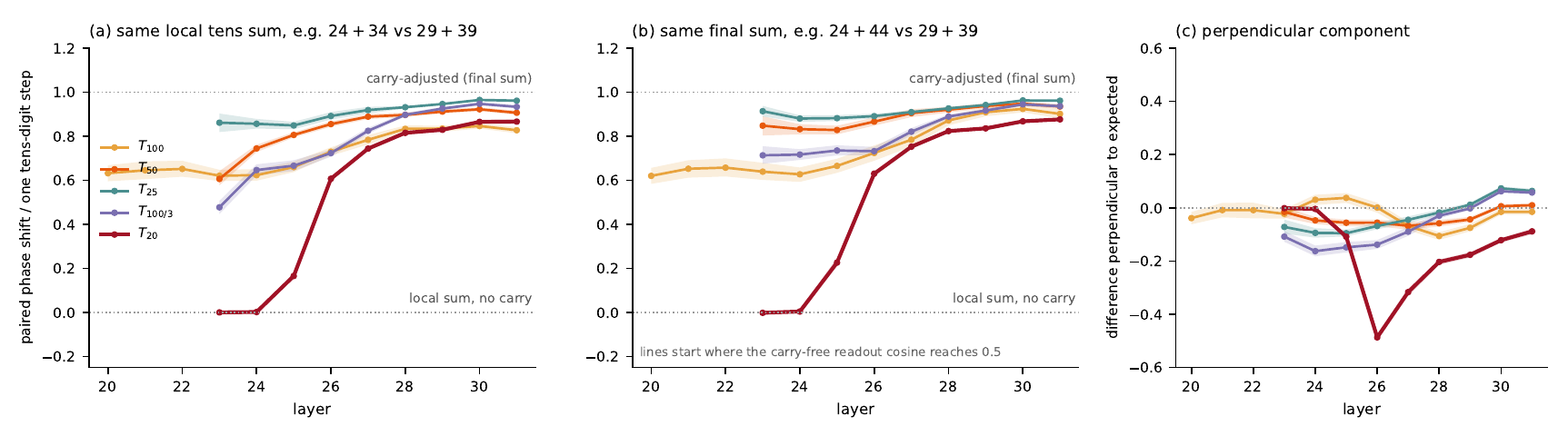}
    \caption{The two ways of matching pairs give similar estimates of the carry
    effect. Let \(\Delta\theta\) be the circular mean of the paired phase
    differences, taken on a consistent branch. We plot
    (a) \(\Delta\theta/\delta\) for equal local sums and
    (b) \(1+\Delta\theta/\delta\) for equal final sums. A full carry gives
    1 in both panels. (c) The component perpendicular to the expected change.
    The readout threshold and intervals are as in \cref{fig:carry}.}
    \label{fig:carry-appendix}
\end{figure}

At layer~30 the mean shift along this vector is 0.84--0.93 of the
expected change (\cref{fig:carry}a,b). The angular error is \(7^\circ\)
for \(T_{20}\) and \(0.4^\circ\)--\(4.7^\circ\) for the other harmonics.
Both matching procedures agree. The perpendicular component stays small
except for \(T_{20}\) at layers~25--27 (\cref{fig:carry-appendix}).
These paired differences leave open whether a single mechanism updates
all five harmonics.

\begin{table}[H]
\centering
\small
    \caption{Mean phase with a carry relative to the phase without one in Qwen
    at layer~30, in degrees. The expected difference is zero for equal
    final sums and one digit increment for equal local sums.}
    \label{tab:carry-phase}
\begin{tabular}{lrrr}
\toprule
Period & Same final sum & Same local sum & One-digit increment \\
\midrule
$T_{20}$   & $-23.8$ & $155.7$ & $180$ \\
$T_{50}$   & $-3.8$  & $66.4$  & $72$  \\
$T_{100}$  & $-2.7$  & $30.5$  & $36$  \\
$T_{100/3}$ & $-6.0$ & $102.3$ & $108$ \\
$T_{25}$   & $-5.4$  & $138.9$ & $144$ \\
\bottomrule
\end{tabular}
\end{table}

\section{Addition in Bases 6 through 10}
\label{app:radix}

\subsection{Training Data and Model Configuration}
\label{app:reproducibility}

\paragraph{Training data.}
We interleave 9,786,141 equations with a fixed copy of ClimbMix
(\cref{tab:arithmetic-mixture}). Most add two numbers. Five other types
of equations expose the models to arithmetic in several forms.

We shuffle the equations with a Feistel permutation (seed 42) and insert
documents of 16 equations at roughly equal intervals in 150 of 170 shards.
Shards 0--83 receive 4,078 documents each and shards 84--149 receive
4,077 each. Shards 150--169 contain only web text.

\begin{table}[H]
    \centering
    \caption{Equations in the shared corpus. Each ordered pair in the first row
    appears twice. We count \(a+b\) and \(b+a\) separately when \(a\ne b\).}
    \label{tab:arithmetic-mixture}
    \small
    \begin{tabular}{@{}llrr@{}}
        \toprule
        Family & Construction & Equations & Share \\
        \midrule
        $a+b=c$ & $0\leq a,b\leq 2000$, each ordered pair twice & 8,008,002 & 81.83\% \\
        $a+b+c=d$ & $0\leq a,b,c\leq 200$, without replacement & 1,000,000 & 10.22\% \\
        $a-b=c$ & $0\leq b\leq a\leq2000$, without replacement & 500,000 & 5.11\% \\
        $a\times b=c$ & $0\leq a\leq 2000$, $1\leq b\leq20$ & 40,020 & 0.41\% \\
        $c/b=a$ & Inverses of the multiplication examples & 40,020 & 0.41\% \\
        $a\bmod m=r$ & $0\leq a\leq2000$, $2\leq m\leq100$ & 198,099 & 2.02\% \\
        \midrule
        Total & & 9,786,141 & 100.00\% \\
        \bottomrule
    \end{tabular}
\end{table}

\paragraph{Changing the numeral base.}
We generate each corpus for bases~6 through~9 directly from the shared
decimal corpus. In both equations and web text, we read each maximal
string of ASCII digits as a decimal integer and rewrite it in the target
base. We convert digit strings in decimal fractions and scientific
notation separately, preserving all other text, shard and document order,
and the positions of the equations.

The main base-10 corpus includes 5,002,000 more addition equations.%
\footnote{\href{https://huggingface.co/datasets/Yujivus/nanochat-climbmix-arithmetic-base10-3000}{Expanded base-10 training corpus on Hugging Face.}}
Each additional ordered pair occurs once. Both operands lie between
0 and 3,000 and at least one exceeds 2,000. We also evaluate a base-10
model trained on the shared corpus (Appendices~\ref{app:radix-deletion}
and~\ref{app:radix-carry-mlp}).

\paragraph{Models and training.}
All five 126M-parameter NanoChat models share a digit-level tokenizer,
training procedure, and random seed. Each decoder-only transformer has
eight layers, residual width 512, four attention heads, four key/value
heads, the \texttt{SSSL} attention window pattern, and 32,768 tokens
in its vocabulary. We train each model to predict the next token for
7,680 steps with a context length of 2,048 and a global batch of 262,144
tokens. Numeral length varies with the base, so the same budget of about
two billion tokens takes each run to a slightly different point in the
corpus.

\subsection{Which Periods Can We Decode from the Residual Stream?}
\label{app:radix-fourier-probe}

\begin{figure}[p]
    \centering
    \includegraphics[page=1,width=0.49\linewidth]{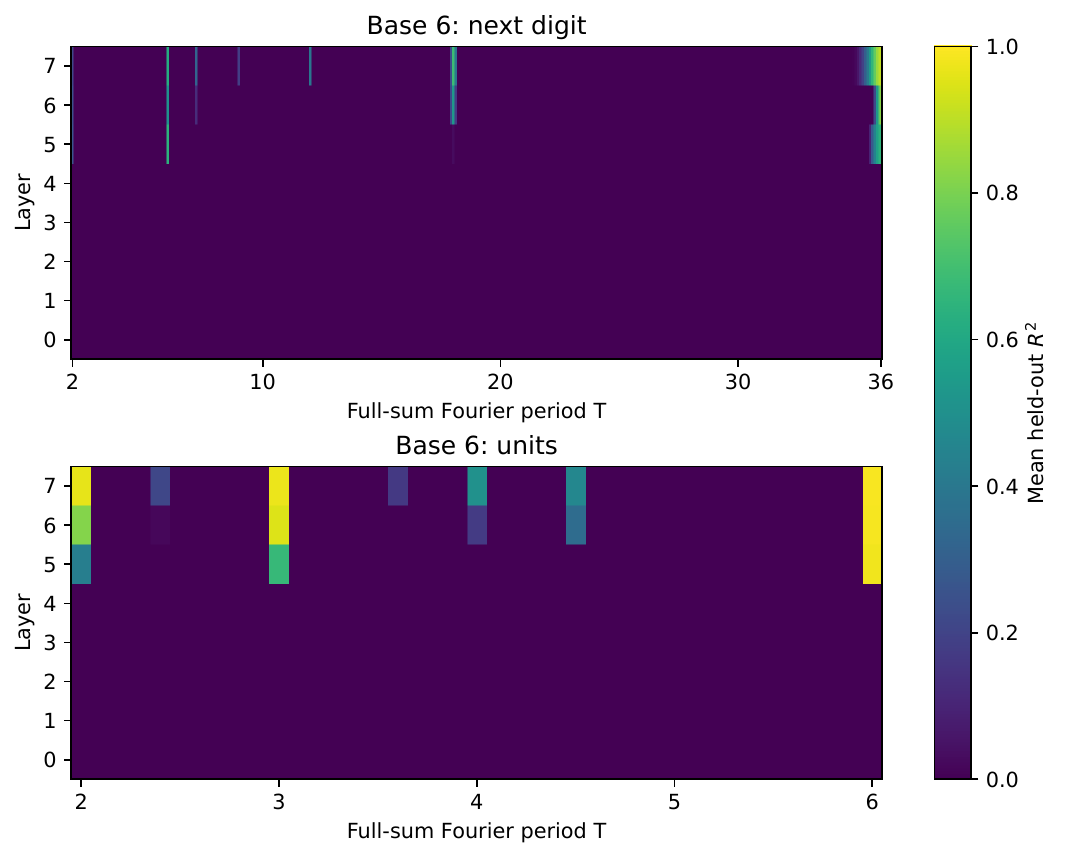}\hfill
    \includegraphics[page=2,width=0.49\linewidth]{fig_fourier_probe_five_bases.pdf}\par\smallskip
    \includegraphics[page=3,width=0.49\linewidth]{fig_fourier_probe_five_bases.pdf}\hfill
    \includegraphics[page=4,width=0.49\linewidth]{fig_fourier_probe_five_bases.pdf}\par\smallskip
    \includegraphics[page=5,width=0.49\linewidth]{fig_fourier_probe_five_bases.pdf}
    \caption{Mean held-out \(R^2\) for decoding the Fourier coordinates of the sum
    at period \(T\) after each layer, before the next digit (top of each
    panel) and the units digit (bottom). The brightest bands in the bottom
    plots follow \(b/k\). Some fainter bands follow \(b^2/k\), including
    \(4\) and \(4.5\) in base-6, \(4.9\) in base-7, and \(5.4\) and \(8.1\)
    in base-9. We clip the color scale to \([0,1]\).}
    \label{fig:radix-fourier-probe}
\end{figure}

Before the units digit, we can decode the harmonics \(b/k\) in every
base (\cref{fig:radix-fourier-probe}), including \(7/2\) and \(7/3\)
in base-7 and \(9/2\) and \(9/4\) in base-9. We next test how patching
these features changes the prediction.

\subsection{Patching the Harmonics at Two Digit Positions}
\label{app:radix-systematic}

\paragraph{Choosing pairs of problems.}
We write sums as \(b^2q+s\) and include every suffix \(s=0,\ldots,b^2-1\).
We fit on even \(q=8,10,\ldots,36\) and evaluate on odd \(q=9,11,\ldots,37\).
For each sum, we sample 12 distinct ordered pairs of operands between
0 and 2,000, balancing examples with and without a carry where possible.

We keep initially correct examples. Cycling through sums gives 4,000
fitting examples per setting (3,999 for the sevens digit in base-7).
We choose 1,500 evaluation pairs with distinct original inputs, balancing
the eligible combinations of block, original digit, and target digit.
Pairs match on answer prefix, lower digits, and incoming carry.
We reuse these pairs for separate patches after each layer from 0 to 7.

\paragraph{Fitting and patching.}
At position \(j=0,1\), we fit periods \(b^{j+1}/k\) from \(k=\lfloor b/2\rfloor\)
down to \(1\), protecting \(T_b\) at the second position. We use the
centered patch in \cref{eq:phase-target} and the fits in
Appendix~\ref{app:method-details} with cutoff
\(\max(10^{-12},10^{-6}\sigma_{\max})\). We stop if the original radius
exceeds \(10^{-10}\) and the counterfactual radius is at most \(10^{-10}\).

We fix the fits, centers, and individual changes across subsets. We also
sum the changes before orthogonalization and check the full logits after
self-patches at each layer. For the two-position experiments we use
2,000 paired bootstrap samples. We use normal approximations for the
gate matrices. We do not adjust intervals for multiple comparisons.

\paragraph{Which harmonics have the largest effects?}
At layer~7 the full family increases the margin by 31.3--35.6 nats
(\cref{tab:radix-controls}). The first two harmonics together recover
55--91\% of this gain and give 34--93\% target following. Both fractions
are lowest in base-10.

The fundamental accounts for 21.8 of 34.7 nats at units in base-6.
In base-7, individual gains range from 9.3 to 13.6 nats.
In base-8, periods \(8\) and \(4\) give similar gains (12.4 and 12.5
nats), while parity gives 1.9. In base-9, period \(9/2\) exceeds the
fundamental (12.6 vs.\ 11.6 nats), followed by periods \(3\) and \(9/4\)
(5.8 and 5.6 nats). In base-10, period \(10/3\) gives 9.2 nats, between
periods \(10\) and \(5\) (10.6 and 8.4 nats). Parity gives 1.8 nats.
The pattern is similar at the next digit.

\begin{figure}[H]
    \centering
    \includegraphics[width=0.95\linewidth]{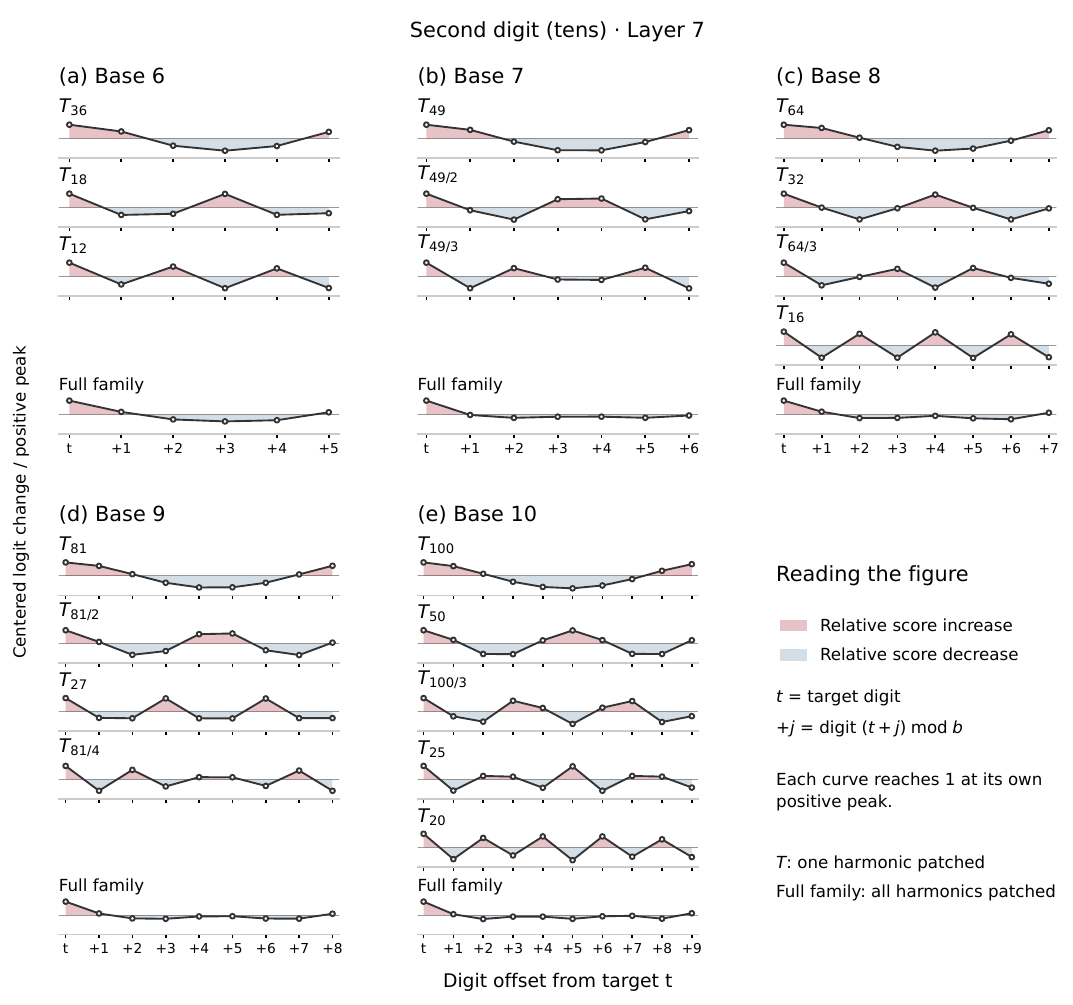}
    \caption{Logit changes at the next digit after patching the harmonics in
    \cref{fig:harmonic-writes} with each period multiplied by the base.
    We patch after layer~7 on 1,500 pairs per base.
    We center logit changes across digits, align them to \(t\), and divide
    each mean curve by its own positive peak.}
    \label{fig:harmonic-writes-next}
\end{figure}

\clearpage
\paragraph{Which digits does each harmonic favor?}
Period \(3\) favors \(t\) and \(t+3\) in base-6 and also \(t+6\) in
base-9, modulo the base (\cref{fig:harmonic-writes}). Period \(4\) in
base-8 and period \(5\) in base-10 favor \(t\) and \(t+b/2\). In even bases,
period \(2\) favors digits of the target's parity and gives the smallest
peaks (0.79--1.60 nats). Each harmonic in base-7 peaks at the target,
as do the fundamental and the full family in every base. The same
pattern holds at the next digit (\cref{fig:harmonic-writes-next}).

\paragraph{How closely do the effects add?}
At layer~7 the joint gain differs from the sum of individual gains by
at most 4.2\% (base-7 units) and by at most 1.5\% in five of ten settings.
Across layers where the joint gain reaches 10 nats, the ratio ranges
from 0.84 to 1.26 (\cref{tab:radix-additivity-blocks}), compared with
1.6--2.2 at layer~28 in Qwen (Appendix~\ref{app:qwen-interactions}).

\begin{table}[H]
    \centering
    \small
    \caption{Joint gain divided by the sum of individual gains in NanoChat. Columns
    give the layer after which we patch. Dashes mark joint gains below 10 nats.}
    \label{tab:radix-additivity-blocks}
    \begin{tabular}{rlrrrrrrr}
        \toprule
        Base & Position & 1 & 2 & 3 & 4 & 5 & 6 & 7 \\
        \midrule
    6 & units & -- & -- & -- & -- & 0.99 & 0.99 & 1.01 \\
    6 & next & -- & -- & -- & -- & 0.99 & 1.03 & 1.01 \\
    7 & units & -- & -- & 0.92 & 0.98 & 0.95 & 0.94 & 0.96 \\
    7 & next & -- & -- & -- & 1.12 & 0.99 & 1.00 & 1.00 \\
    8 & units & 1.15 & 1.10 & 1.10 & 0.86 & 0.95 & 0.95 & 1.00 \\
    8 & next & 1.26 & -- & -- & 0.98 & 1.01 & 1.01 & 1.03 \\
    9 & units & -- & -- & 0.84 & 0.89 & 0.90 & 0.93 & 1.00 \\
    9 & next & -- & -- & 0.95 & 1.00 & 0.96 & 0.99 & 1.04 \\
    10 & units & -- & -- & 0.94 & 0.96 & 0.91 & 0.92 & 0.98 \\
    10 & next & -- & -- & 1.07 & 1.07 & 1.02 & 1.01 & 1.03 \\
        \bottomrule
    \end{tabular}
\end{table}

\subsection{Patching Periods Outside the Harmonic Family}
\label{app:radix-controls}

At layer~7, patching as many control periods as native harmonics makes
the counterfactual digit the top prediction in 0.3--1.7\% of cases,
compared with 88.1--99.5\% for the native family
(\cref{tab:radix-controls}). A single control period increases the
margin by 0.2--3.0 nats and gives at most 0.5\% target following.

\begin{table}[H]
    \centering
    \small
    \setlength{\tabcolsep}{4pt}
    \caption{Patching native and control families after layer~7 on the same 1,500
    pairs per setting. \(\Delta m\) is the mean margin gain in nats.
    \emph{Follow} gives the percentage of predictions matching the target.}
    \label{tab:radix-controls}
    \begin{tabular}{llcrrrr}
    \toprule
    & & & \multicolumn{2}{c}{Native} & \multicolumn{2}{c}{Control} \\
    Base & Position & Control periods & $\Delta m$ & Follow & $\Delta m$ & Follow \\
    \midrule
    6 & Units & $\{9,10,15\}$ & 34.69 & 99.5 & 5.90 & 1.6 \\
    6 & Next & $\{54,60,90\}$ & 33.39 & 97.3 & 1.90 & 0.3 \\
    7 & Units & $\{3,5,10\}$ & 33.76 & 97.3 & 3.97 & 1.3 \\
    7 & Next & $\{21,35,70\}$ & 33.17 & 96.6 & 2.70 & 0.3 \\
    8 & Units & $\{3,5,6,10\}$ & 31.31 & 94.7 & 4.09 & 0.6 \\
    8 & Next & $\{24,40,48,80\}$ & 31.60 & 98.0 & 2.97 & 0.4 \\
    9 & Units & $\{5,10,15,30\}$ & 35.57 & 88.1 & 7.11 & 1.7 \\
    9 & Next & $\{45,90,135,270\}$ & 34.06 & 98.6 & 4.77 & 0.7 \\
    10 & Units & $\{3,6,12,13,15\}$ & 33.16 & 91.9 & 5.61 & 1.7 \\
    10 & Next & $\{30,60,120,130,150\}$ & 32.28 & 97.7 & 3.59 & 0.9 \\
    \bottomrule
    \end{tabular}
\end{table}

\paragraph{Choosing the control periods.}
We use the same examples, ridge regression, centering, and patches as
in Appendix~\ref{app:radix-systematic}. We orthogonalize the control
subspaces from shortest to longest period, allowing overlap with the
native family. At the next digit we multiply periods by the base and
protect \(T_b\). Self-patches reproduce all logits exactly. Unpatched
digit logits agree across runs.

In an initial set of controls, some Fourier labels correlated weakly with
native labels (\(|r|\approx0.05\)--\(0.06\) on the fitting set, e.g., periods
\(42\) and \(36\) in base-6). Because native features dominate the
activation covariance, even these correlations could yield similar
subspaces. Patching these controls gave gains of up to 18.7 nats.
We replaced them. In the final set, each control label has
\(|r|\leq0.015\) with every native label on both splits.

\begin{figure}[p]
    \centering
    \includegraphics[width=0.82\linewidth]{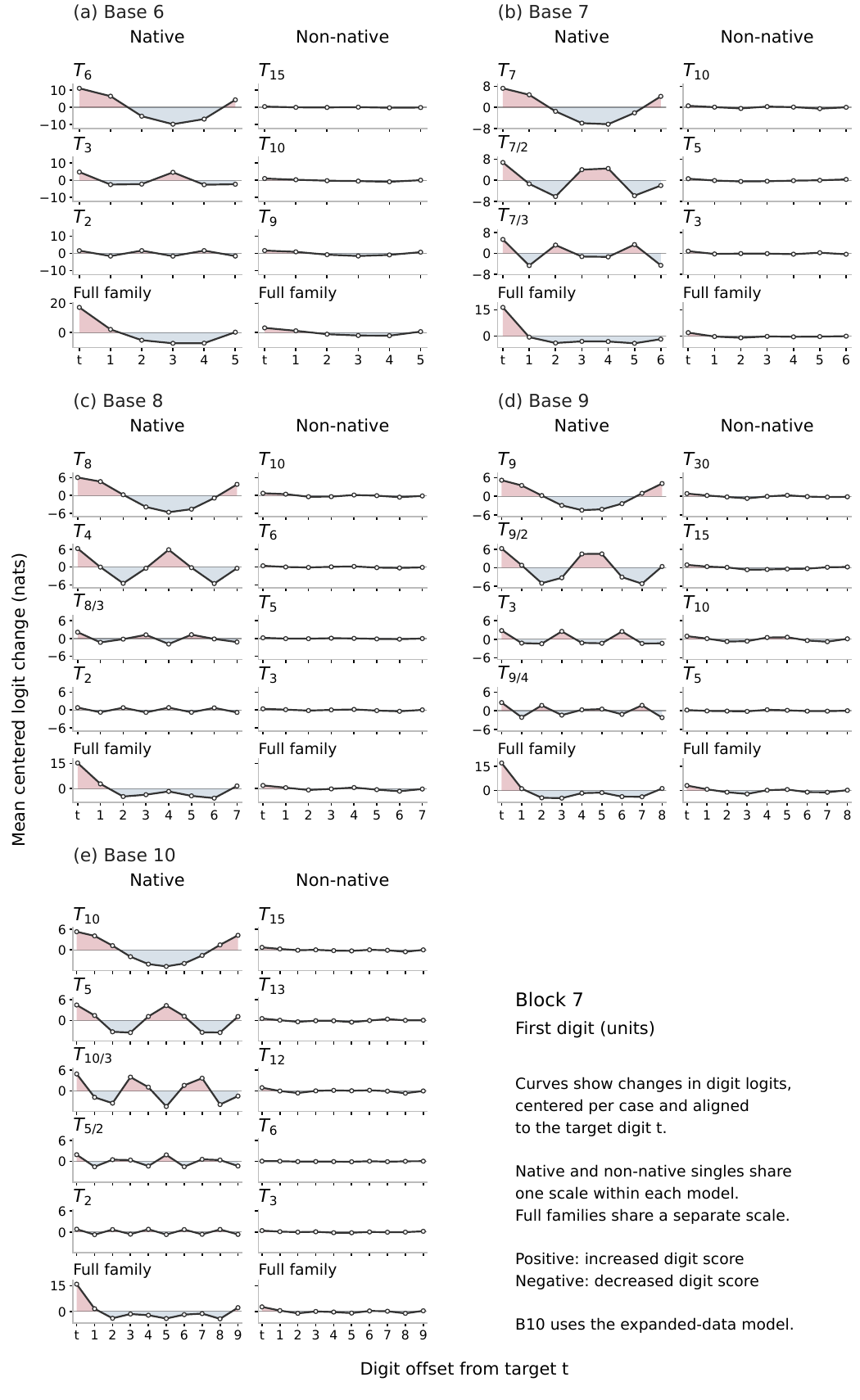}
    \caption{Changes in units-digit logits after layer~7 (\(n=1{,}500\) per base).
    We center changes across digits, align them to \(t\), and average over
    pairs. Each base uses one scale for individual periods and another
    for full families. \Cref{fig:harmonic-writes} normalizes each native
    curve separately. Base-10 uses the expanded corpus
    (Appendix~\ref{app:reproducibility}).}
    \label{fig:native-control}
\end{figure}

\begin{figure}[p]
    \centering
    \includegraphics[width=0.82\linewidth]{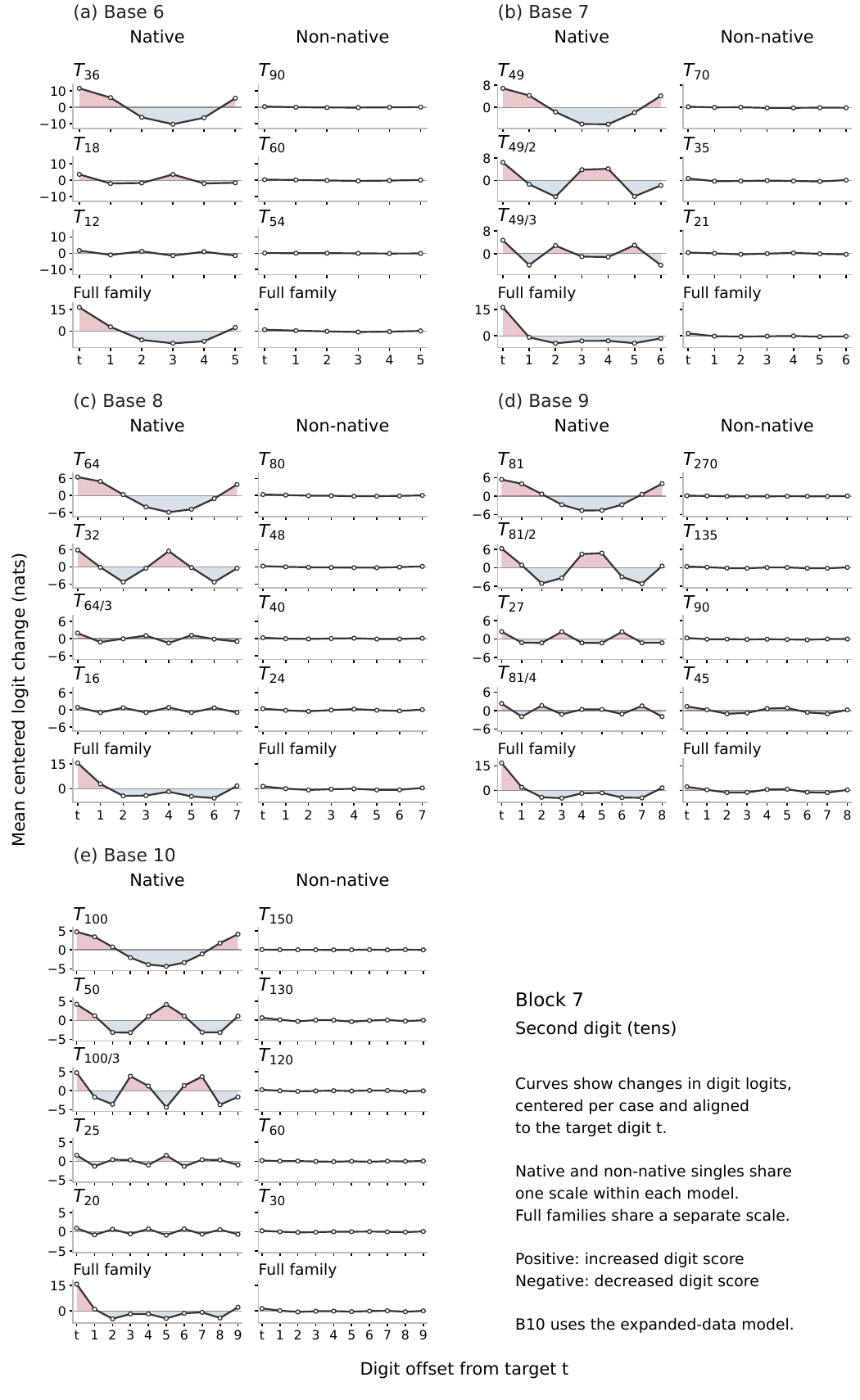}
    \caption{Changes in logits for the digit to the left of units after layer~7
    (\(n=1{,}500\) per base). We use the periods in \cref{tab:radix-controls}
    and the alignment and scaling in \cref{fig:native-control}.}
    \label{fig:native-control-next}
\end{figure}

\paragraph{Why do some controls increase the margin?}
The fitted subspaces reveal little about their own periods. Held-out
\(R^2\) is at most 0.015 and negative for 37 of the 38 subspaces.
None produces a logit pattern at its own period
(\cref{fig:native-control,fig:native-control-next}).

The larger gains occur where the control subspaces overlap more with
the native family. The native family accounts for 4.6--38.3\% of each
subspace's energy, compared with 1.0--2.0\% expected for a random
plane in 512 dimensions. Overlap correlates with gain within each base
(\(r=0.80\)--\(0.94\)) and across all 38 subspaces (\(r=0.62\),
Spearman \(\rho=0.60\)). Mean overlap is 8.0--14.9\% in bases~6--8,
19.6\% in base-9, and 18.6\% in base-10. The last two also have the
largest combined control gains across positions.

\paragraph{Does parity affect the units digit in base-7?}
The operands' parities determine the parity of the sum in any base,
yet period \(2\) lies outside the base-7 family. We fit a direction
for parity and patch the sign given by the counterfactual sum. The
layer-7 gain is 4.6 nats and target following never exceeds 2.8\%
at any layer.

After removing overlap with the native family, the patch changes none
of the 1,500 predictions at layer~7 (mean gain \(-0.010\) nats, 95\%
interval \([-0.062,0.043]\)). The largest gain is 1.6 nats at layer~4.
Using the sign of the counterfactual activation gives the same result.
We test only this direction at the units position.

\subsection{Deleting the Harmonic Family}
\label{app:radix-deletion}

How much does the model rely on the harmonics to predict the correct
digit? We delete the full family by setting its centered coordinates
to zero. With \(Q\) the concatenated bases and \(c\) their fitted centers,
we set \(h'=h-Q(Q^\top h-c)\). This preserves the orthogonal complement,
including the protected lower-position fundamental. We reuse the fits
and 1,500 original inputs per setting from the corresponding patching
runs. Self-patches reproduce the logits exactly.

We test both positions in bases~6, 7, and~8 and in the base-10 model
trained on the shared corpus. At layer~7 the correct digit's logit
exceeds the mean of the others by 16.4--17.5 nats. Deleting the family
reduces this difference to between \(-1.2\) and \(1.1\) nats and lowers
accuracy by 77--89 percentage points.

Deletion removes the original digit's advantage. Replacing its phase
with the counterfactual phase (\cref{fig:method}c) can also give the
target a similar advantage. We therefore compare the patch gain with
twice the change in margin under deletion. Their ratio ranges from
0.93 to 1.00 across the eight settings.

\subsection{Patching the Other Digit's Harmonics}
\label{app:radix-harmonics}

Does one digit's family also control the other digit? In an earlier
experiment in bases~7 and~8 we fit the other digit's harmonics at the
tested token, allowing overlap with the native subspaces. We patch
after layer~7 without centering on 1,500 pairs per setting.

At units, the control input has the wrong phase for the next digit's
harmonics. At the next position, holding the units digit fixed gives
every candidate the same units phases. The control input therefore
has a different digit but the same phases.

A single period changes at most one prediction in 1,500. Patching all
three or four together gives at most 0.80\% target following, even with
half to two thirds the norm of the native patch
(\cref{tab:radix-cross-main}).

\begin{table}[H]
\centering
\small
    \caption{Target following (\%) after patching the other position's full
    family at layer~7. Each row compares the target input (\emph{Correct})
    and a control input (\emph{Null}) in the uncentered experiment
    (\(n=1{,}500\) per setting).}
    \label{tab:radix-cross-main}
\begin{tabular}{lllrr}
\toprule
Base & Tested position & Cross periods & Correct & Null \\
\midrule
7 & Units & $T_{49},T_{49/2},T_{49/3}$ & 0.00 & 0.00 \\
7 & Sevens & $T_7,T_{7/2},T_{7/3}$ & 0.80 & 0.33 \\
8 & Units & $T_{64},T_{32},T_{64/3},T_{16}$ & 0.00 & 0.00 \\
8 & Eights & $T_8,T_4,T_{8/3},T_2$ & 0.00 & 0.00 \\
\bottomrule
\end{tabular}
\end{table}

\clearpage
\subsection{Selecting MLP Neurons and Measuring the Carry}
\label{app:radix-carry-mlp}

\paragraph{Which neurons write to each harmonic?}
NanoChat neuron \(i\) contributes \(z_iw_i\) to the residual stream,
where \(z_i=\operatorname{ReLU}(v_i)^2\) and \(w_i\) is its output vector.
We rank the 2,048 neurons per layer separately for each
digit on the fitting data from Appendix~\ref{app:radix-systematic}.

Let \(\widetilde z_{i,T}\) be the zero-mean prediction of a centered
ridge regression (\(\lambda=1\)) from \(\phi_T(n)\) to \(z_i\), using
only the cosine for period \(2\). We weight its mean square by how strongly
\(w_i\) projects onto the harmonic subspace \(Q_T\) and normalize
across neurons to give each harmonic equal weight,
\begin{equation}
    E_{i,T}=\mathbb E_{\mathrm{fit}}\!\left[\widetilde z_{i,T}^{\,2}\right]
        \left\|Q_T^\top w_i\right\|_2^2,\qquad
    S_i=\sum_T\frac{E_{i,T}}{\sum_j E_{j,T}}.
    \label{eq:radix-mlp-score}
\end{equation}

\paragraph{Patching the selected neurons.}
On held-out pairs we patch only the top 3, 5, 11, or 21 neurons by
\(S_i\) per layer (about 0.1\%, 0.2\%, 0.5\%, or 1\%) in all eight
layers at once. We compare with three random sets of 21 neurons per
layer and with all MLP neurons (\cref{fig:mlp-steer-bases}).
Patching all neurons gives 100\% target following in the main base-10
model and 78\% in the model trained on the shared corpus.

At layer~7, the top 21 neurons for the two digits overlap by 17--19
neurons in bases~6--9 and 20 in base-10.

\paragraph{How far does the phase shift at the carry?}
We fix the answer prefix and vary the units sum from \(0\) to \(2b-2\)
in held-out contexts (18 in base-10). Before the next digit, we read the
phase of \(T_{b^2}\) from the residual stream (\cref{fig:carry-bases}).
The slope before the carry is near zero in every base. In base-10 it is
\(0.03^\circ\)--\(0.09^\circ\) per unit, compared with \(3.6^\circ\)
for a gradual advance.

At layer~7, the phase advances by 56--71\% of the distance between
adjacent digits on average (\cref{tab:radix-carry-steps}). It crosses
the midpoint in 56--90\% of contexts per base, yet every answer is
correct. A midpoint rule on this phase alone would miss some predictions.

\begin{table}[H]
    \centering
    \small
    \caption{Mean change in the \(T_{b^2}\) phase at layer~7 as the units sum
    increases from \(b-1\) to \(b\). In every base the shift exceeds
    half the distance between adjacent digits.}
    \label{tab:radix-carry-steps}
    \begin{tabular}{rrrrr}
        \toprule
        Base $b$ & Carry step ($^\circ$) & One digit ($360^\circ/b$) & Midpoint ($180^\circ/b$) & Share of one digit \\
        \midrule
        6  & 39.1 & 60.0 & 30.0 & 65\% \\
        7  & 31.1 & 51.4 & 25.7 & 60\% \\
        8  & 25.4 & 45.0 & 22.5 & 56\% \\
        9  & 28.6 & 40.0 & 20.0 & 71\% \\
        10 & 25.7 & 36.0 & 18.0 & 71\% \\
        \bottomrule
    \end{tabular}
\end{table}

In base-10, the ratio of the carry step to the mean preceding step,
measured without a decoder, rises from 7.5 at layer~4 to 9.9 at layer~7.
The units fundamental decodes poorly here (\(R^2=0.10\)--\(0.14\)),
so we cannot infer a fixed ratio of units and tens phase rates.

\section{Additional Controls}
\label{app:extra-controls}

\subsection{Does Pythia Use Harmonics at the Operand Tokens?}
\label{app:pythia}

Could the model form the harmonics only when it prepares the answer?
We test this by patching the two operands in Pythia-6.9B, which
represents every integer from \(0\) to \(198\) as one token.

We prompt Pythia with \texttt{Output ONLY a number. \{a\}+\{b\}=}
for all \(a,b\) from \(0\) to \(99\). Of the 7,963 correct answers
in 10,000 problems, we use 4,000 for fitting and 1,500 held-out
examples per site for evaluation. We fit and orthogonalize
\(T_2,T_{5/2},T_{10/3},T_5,T_{10}\) in that order (\cref{sec:methods}).

Since Pythia predicts the whole sum at once, we score each units digit
by the log-sum-exp of the logits of single-token answers ending in it.
The margin is the log ratio of the corresponding probability masses.
We count a prediction as following the target if its units digit matches.

\paragraph{Patching the answer.}
At the \texttt{=} token after layer~26, we patch the sum's harmonics
from a sum with the same higher digits. Pythia predicts the target
units digit in 86.7\% of cases. The joint gain is 1.04 times the sum
of individual gains. Each loss from leaving a harmonic out is within
0.1 nats of its individual gain.

\paragraph{Patching the operands.}
We fit each operand's units harmonics at its own token separately
for each layer. We then patch the counterfactual operands' coordinates
in layers~0--17 in one forward pass. The prediction ends in the units
digit of the counterfactual sum in 88.1\% of cases, compared with 9.2\%
for shuffled operands and 0.4\% for the operands' own coordinates
(\cref{tab:pythia-harmonics}). Thus harmonics at the operand tokens
influence the predicted sum. Patching all 18 layers together leaves
open which layers suffice.

\begin{table}[H]
    \centering
    \small
    \caption{Pythia interventions on 1,500 examples per site. Each harmonic column
    gives the individual gain and the loss from leaving that harmonic out,
    in nats. The last two columns give the full-family gain and target
    following.}
    \label{tab:pythia-harmonics}
    \setlength{\tabcolsep}{4pt}
    \begin{tabular}{lccccccc}
        \toprule
        Site & $T_{10}$ & $T_5$ & $T_{10/3}$ & $T_{5/2}$ & $T_2$ & Family & Following \\
        \midrule
        Answer, layer 26 & 1.9 / 2.0 & 2.7 / 2.8 & 0.55 / 0.57 & 0.87 / 0.92 & 2.4 / 2.5 & 8.7 & 86.7\% \\
        Operands, layers 0--17 & 2.0 / 1.3 & 3.7 / 2.6 & 0.31 / 0.10 & 1.15 / 0.61 & 3.4 / 2.9 & 9.3 & 88.1\% \\
        \quad own values & & & & & & 0.3 & 0.4\% \\
        \quad shuffled operands & & & & & & 4.9 & 9.2\% \\
        \bottomrule
    \end{tabular}
\end{table}

\subsection{Can Qwen Combine Phases from Two Different Problems?}
\label{app:qwen-chimera}

Suppose the original sum ends in \(4\). We take the period-\(5\) phase
from a sum ending in \(2\) and the period-\(2\) sign from one ending
in \(3\). The first allows \(2\) or \(7\), and the second specifies
an odd digit. Only \(7\) satisfies both conditions,
even though neither counterfactual sum ends in \(7\).

We test this prediction after layer~30 in Qwen, drawing on experiments
that swap phases between images \citep{oppenheim1981importance,yildirim2026phase}.
We preserve the original magnitudes and repeat the test for tens
(periods \(20\) and \(50\)) and hundreds (periods \(200\) and \(500\)).

\begin{figure}[H]
    \centering
    \includegraphics[width=0.52\linewidth]{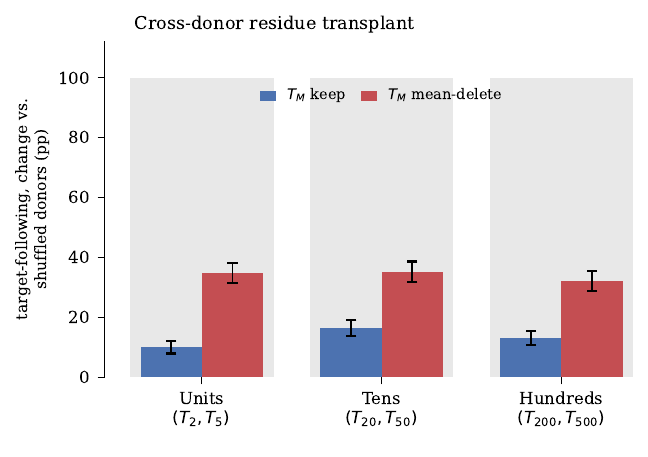}
    \caption{Increase in target following over norm-matched shuffled phases in Qwen
    (\(n=800\) per condition). We keep the original fundamental
    (\emph{keep}) or set it to its fitting-set mean (\emph{mean-delete}).
    \(T_M\) denotes \(T_{10}\) for units, \(T_{100}\) for tens, and
    \(T_{1000}\) for hundreds.}
    \label{fig:qwen-chimera}
\end{figure}

We compare target following with a control that shuffles the phases
and matches the patch norm. With the fundamental unchanged, the gain
over this control is 10.0 percentage points for units, 16.3 for tens,
and 13.0 for hundreds. Setting the fundamental to its fitting-set mean
raises the gains to 34.8, 35.3, and 32.3 points, respectively
(\cref{fig:qwen-chimera}). Qwen thus combines phases from two problems
to favor a third digit.

